\pdfoutput=1
\documentclass[10pt,twocolumn,letterpaper]{article}
\usepackage[pagenumbers]{cvpr}
\usepackage{multirow}
\usepackage{array}
\usepackage{float}
\usepackage{placeins}
\floatstyle{ruled}
\newfloat{algorithm}{tbp}{loa}
\floatname{algorithm}{Algorithm}
\newcommand{\method}{TTT-Drive\xspace}

\usepackage{cuted}

\definecolor{cvprblue}{rgb}{0.21,0.49,0.74}
\usepackage[pagebackref,breaklinks,colorlinks,allcolors=cvprblue]{hyperref}
\hypersetup{
  pdftitle={TTT-Drive: Test-Time Scene Memory for Feed-Forward Dynamic Urban Reconstruction},
  pdfauthor={Duochao Shi, Weijie Wang, Donny Y. Chen, Huanyi Zheng, Jia-Wang Bian, Bohan Zhuang, Hao Chen, Chunhua Shen},
  pdfsubject={}
}
\title{TTT-Drive: Test-Time Scene Memory for Feed-Forward Dynamic Urban Reconstruction}
\author{
  Duochao Shi\textsuperscript{1}\quad
  Weijie Wang\textsuperscript{1}\quad
  Donny Y. Chen\textsuperscript{2}\quad
  Huanyi Zheng\textsuperscript{1}\\
  Jia-Wang Bian\textsuperscript{3}\quad
  Bohan Zhuang\textsuperscript{1}\quad
  Hao Chen\textsuperscript{1}\quad
  Chunhua Shen\textsuperscript{1}\\[0.5em]
  \textsuperscript{1}State Key Laboratory of CAD\&CG, Zhejiang University\\
  \textsuperscript{2}Monash University\qquad
  \textsuperscript{3}Nanyang Technological University
}

\begin{document}
\maketitle
\begin{strip}
\centering
\vspace{-1cm}
\includegraphics[width=\textwidth]{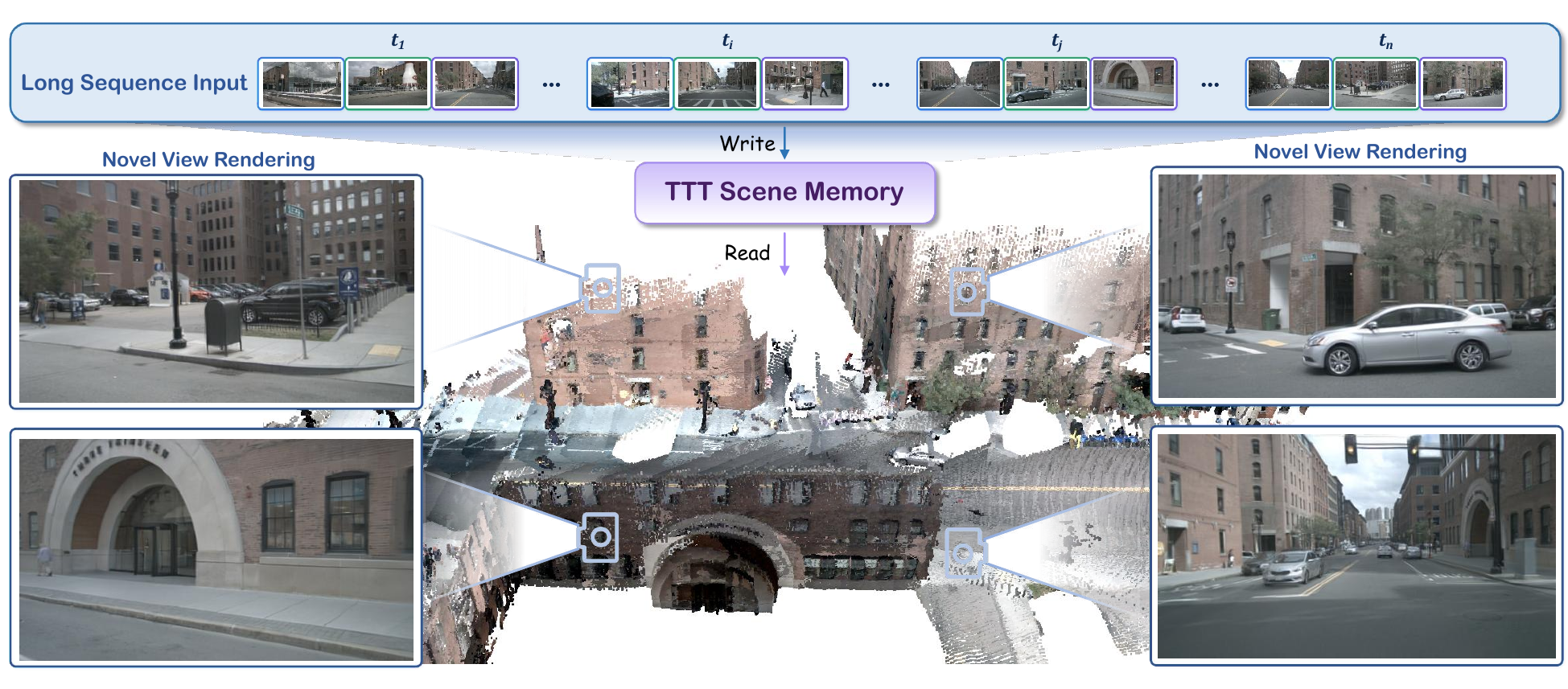}
\captionsetup{hypcap=false}
\captionof{figure}{\textbf{We propose TTT-Drive}, a feed-forward framework that writes a long sequence of synchronized multi-camera observations into a test-time scene memory. Ray-conditioned queries at source-view pixels read the adapted memory to decode Gaussian primitives, which are propagated to the target time and rendered from target-camera viewpoints.}
\captionsetup{hypcap=true}
\label{fig:teaser}
\end{strip}

\begin{abstract}
Feed-forward reconstruction of urban driving scenes must aggregate synchronized multi-camera observations over long temporal horizons while preserving moving traffic participants. Existing methods often rely on global cross-view attention, whose quadratic cost becomes prohibitive for long driving clips. We present TTT-Drive, a local-to-global framework tailored to this structure: views synchronized at each timestep first exchange spatial evidence, and the resulting features are then aggregated into a TTT fast-weight memory. This hierarchy bounds explicit attention while enabling long-range temporal aggregation. To model motion, we separate static and dynamic Gaussians, propagate dynamic instances using object-motion cues, and apply dynamic-region and temporal-warp supervision. On long-horizon nuScenes and zero-shot Waymo and Argoverse 2 evaluations, TTT-Drive outperforms the evaluated baselines in full-image and dynamic-region quality while remaining feasible at horizons where several attention-based methods run out of memory. Our project page: \url{https://aim-uofa.github.io/TTT-Drive/}
\end{abstract}

\section{Introduction}\label{sec:intro}

Feed-forward reconstruction of urban driving scenes requires combining observations from multiple cameras over extended temporal intervals. This setting is challenging for two coupled reasons. First, a driving log contains many synchronized camera views and a long stream of temporally evolving observations. Second, moving vehicles and other traffic participants cannot be naively accumulated into a single static scene representation. A practical system must therefore scale with video duration while preserving the geometry and appearance of transient actors.

Optimization-based neural rendering and dynamic Gaussian splatting methods can produce high-quality urban reconstructions~\cite{wu20244dgs,yan2024street,zhou2024drivinggaussian}, but require time-consuming iterative fitting for every new scene. Such per-scene optimization limits their use in large-scale driving pipelines. Feed-forward reconstruction offers a compelling alternative by directly predicting a renderable scene representation from input views~\cite{hong2023lrm,wang2024dust3r,wang2025vggt}. However, many feed-forward driving methods aggregate source observations with global or large-window cross-view attention~\cite{yang2025storm,chen2025dggt,yu2026recondrive,yu2026streetforward}. With $N$ source tokens, this all-pairs interaction scales quadratically, making long multi-camera clips expensive or infeasible.

This raises a central question: how can a feed-forward driving reconstruction model preserve multi-view reasoning without materializing global spatiotemporal attention? We observe that multi-camera driving data have a natural hierarchy. Cameras captured at the same timestep describe the same instantaneous scene and require direct cross-view matching, whereas observations from different timesteps must be accumulated over a long temporal stream. This structure suggests that local cross-camera interaction and long-range temporal aggregation should not be handled by the same global attention operation.

We present \method, a feed-forward dynamic urban reconstruction framework based on this local-to-global decomposition. Timestamp metadata groups synchronized camera views for a lightweight timestep-local interaction, where they exchange complementary evidence. The consolidated observation then updates a TTT scene memory represented by fast weights~\cite{sun2024learning,behrouz2025titans,zhang2025tttdone}, from which ray-conditioned source-view queries decode Gaussian primitives without explicit temporal encoding. The fast-weight updates form one differentiable forward scan rather than iterative per-scene fitting. With a fixed camera rig and token resolution, explicit attention is bounded within each timestep, while memory construction scales linearly with the number of timesteps. During dynamic Gaussian propagation, source and target timestamps determine the temporal offset used to place moving actors at the requested target time, making this hierarchy suitable for long multi-camera scenes with ego and object motion.

Long-context aggregation alone does not resolve dynamic-scene reconstruction. Moving objects can introduce duplicated geometry, temporal trails, and ghosting when their observations are fused as if they belonged to the static background~\cite{yang2023emernerf,yan2024street,zhou2024drivinggaussian,yang2025storm}. We therefore separate static and dynamic Gaussians and propagate dynamic instances using lightweight object-motion cues that do not require precise object geometry. Dynamic-region reweighting and camera-aware temporal supervision further prioritize the small but visually important regions occupied by moving actors. We also evaluate the dynamic pipeline with automatically estimated cues, directly quantifying its robustness when dataset-provided object inputs are unavailable.

We evaluate \method on nuScenes~\cite{caesar2020nuscenes} under reconstruction intervals from 2 to 16 seconds, where longer intervals cover progressively larger spatiotemporal scene extents. Our method achieves stronger full-image and dynamic-region quality than the evaluated feed-forward baselines while remaining operational at long horizons where several attention-based methods exceed the same memory budget. We additionally evaluate zero-shot transfer from nuScenes to the Waymo Open Dataset~\cite{sun2020scalability} and Argoverse 2~\cite{wilson2023argoverse}, testing robustness to different driving environments and sensor configurations.

In summary, our contributions are:
\begin{itemize}
    \item We introduce a \textbf{local-to-global scene-memory architecture} for long-horizon multi-camera reconstruction: bounded interaction consolidates synchronized views, after which TTT fast weights accumulate the resulting observations across time.
    \item We propose \textbf{motion-aware temporal Gaussian modeling}, using coarse object-motion cues with dynamic-region and camera-aware temporal supervision to suppress motion artifacts.
    \item We establish a \textbf{long-horizon dynamic urban evaluation} on nuScenes and zero-shot evaluations on Waymo and Argoverse 2, including inference without dataset object annotations to quantify practical robustness.
\end{itemize}

\begin{figure*}[t]
  \centering
  \includegraphics[width=\textwidth]{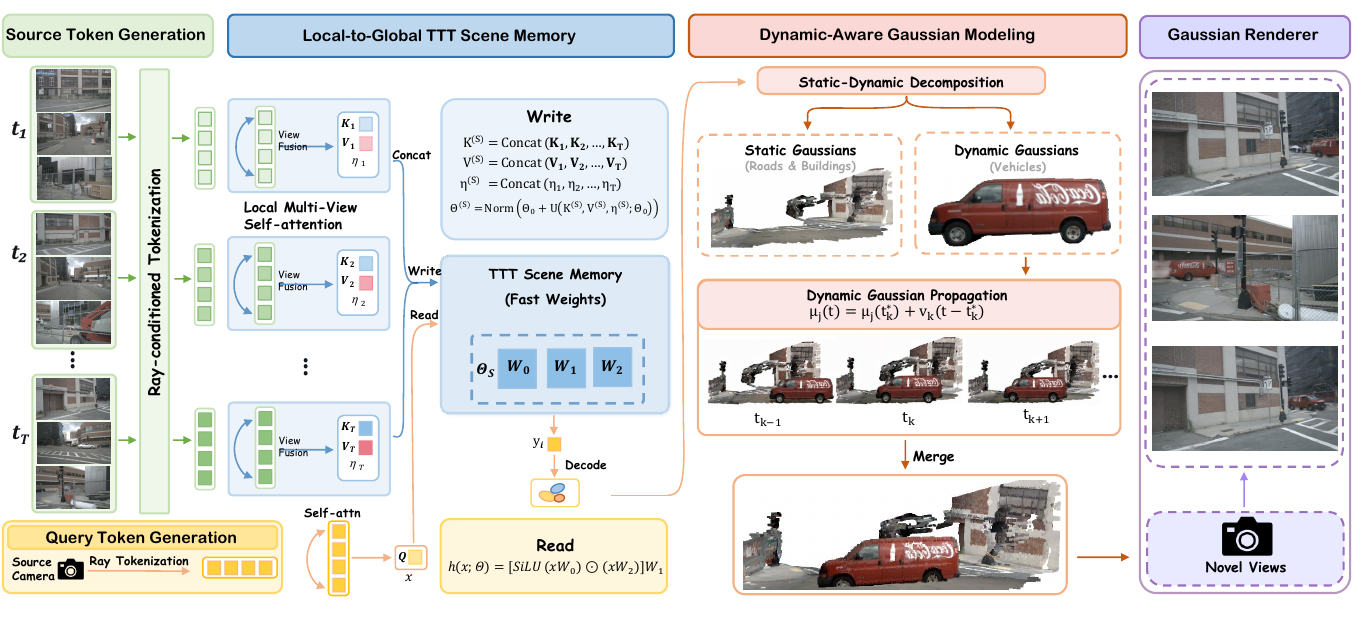}
  \caption{\textbf{Overview of \method.} Synchronized views first exchange complementary evidence within each timestep before updating a scene-specific TTT memory. Source-view queries read from the adapted memory to decode Gaussian primitives, while dynamic Gaussians are propagated with object-motion cues.}
  \label{fig:pipeline}
\end{figure*}
\section{Related Work}\label{sec:related}

\paragraph{Optimization-based Neural Rendering for Urban Scenes.}
NeRF~\cite{mildenhall2020nerf} and its large-scale extensions~\cite{tancik2022blocknerf,turki2022meganerf} established scene-specific neural rendering for city and street-level captures. Dynamic driving methods further incorporate object-centric factorization, sensor models, or static--dynamic decomposition~\cite{ost2021neural,turki2023suds,tonderski2024neurad,yang2023emernerf}, while urban 3D Gaussian Splatting methods model motion, street geometry, semantics, and LiDAR priors~\cite{kerbl20233d,wu20244dgs,chen2023periodic,yan2024street,zhou2024drivinggaussian,zhou2024hugs,cui2024streetsurfgs}. Their high fidelity, however, comes from iterative fitting and often scene-specific priors: every new scene requires minutes or even hours of optimization, precluding online deployment. Our \method instead predicts Gaussians in a single feed-forward pass through learned scene memory, eliminating per-scene optimization.

\paragraph{Feed-forward 3D and Driving Scene Reconstruction.}
Generalizable models directly infer geometry or Gaussians from sparse images~\cite{hong2023lrm,zhang2024gslrm,wang2024dust3r,leroy2024master,wang2025vggt}, and feed-forward splatting removes iterative fitting~\cite{charatan2024pixelsplat,chen2024mvsplat,jiang2025anysplat,xu2025depthsplat,smart2024splatt3r,shi2025revisiting,wang2025zpressor,chen2025longlrm,jin2024lvsm}. Driving-specific methods further predict poses, urban Gaussian volumes, or dynamic Gaussians in one pass~\cite{tian2025drivingforward,miao2025evolsplat,yang2025storm,chen2025dggt,yu2026recondrive,yu2026streetforward,lin2025vgd,wu2025bevgs,zhu2025worldsplat,wang2025drivegen3d}.

Yet methods built on global cross-attention materialize all-pairs interactions among $N$ source tokens, incurring $O(N^2)$ complexity as cameras and frames accumulate. This quadratic bottleneck makes long multi-camera clips prohibitively expensive, regardless of whether reconstruction itself is feed-forward. We confine explicit attention to the fixed set of views within each timestep and accumulate temporal evidence in a compact linear-complexity fast-weight memory, avoiding global spatiotemporal attention.

\paragraph{Efficient Long-Context Modeling and Test-Time Training.}
FlashAttention~\cite{dao2022flashattention} reduces self-attention memory traffic~\cite{vaswani2017attention}, but retains all-pairs interactions. Linear attention, fast weights, state-space models, and Test-Time Training (TTT) instead maintain an evolving state~\cite{katharopoulos2020transformers,shen2021efficient,schlag2021linear,gu2021efficiently,gu2024mamba,dao2024mamba2,sun2020testtime,sun2024learning,behrouz2025titans,zhang2025tttdone,vonoswald2025mesanet,tandon2025e2ettt}.

TTT reconstruction architectures such as tttLRM~\cite{wang2026tttlrm} and FSM~\cite{ma2026fsm} extend fast-weight memory to generic 3D reconstruction, but fail when directly applied to multi-camera driving: a homogeneous input stream cannot separate within-timestep spatial correspondence from cross-frame temporal dynamics. We are the first to introduce TTT fast weights for multi-camera dynamic driving reconstruction through our spatiotemporally decoupled \emph{Local-to-Global TTT}: synchronized cameras first exchange spatial evidence locally, after which their consolidated features update a global temporal memory. Static--dynamic Gaussian propagation then handles simultaneous ego and object motion without global spatiotemporal attention.

\section{Methodology}\label{sec:method}

\subsection{Overview}\label{sec:method-overview}

We consider feed-forward reconstruction of a long urban driving sequence from synchronized multi-camera observations. Given source images $\{\mathbf{I}_{t,c}\}$ with known camera calibration and timestamps, our goal is to construct a Gaussian scene representation that can be rendered at a target pose and time, without per-scene optimization.

Long-horizon driving reconstruction couples two difficulties: the model must accumulate a growing observation stream, yet the observed scene is not entirely static. \method addresses them in this order. We first organize observations according to their camera--time structure and store long-range evidence in a TTT scene memory. We then expose the static-world assumption introduced by temporal aggregation and correct moving actors through dynamic Gaussian propagation. Finally, dynamic-focused supervision ensures that the small image regions affected by motion receive sufficient learning signal.

We first map every source pixel $u$ to a geometry-aware input feature
\begin{equation}
    \mathbf{f}(u)=\bigl[\mathbf{o}(u),\mathbf{d}(u),
    \mathbf{o}(u)\times\mathbf{d}(u),\mathbf{I}_{t,c}(u)\bigr]
    \in\mathbb{R}^{12},
\end{equation}
where $\mathbf{o}(u)$ and $\mathbf{d}(u)$ are its world-space ray origin and unit direction. Non-overlapping patches of these ray-conditioned features are projected into token matrices $\mathbf{X}_{t,c}\in\mathbb{R}^{N\times D}$. This standard tokenization makes observations from different cameras comparable before they enter our scene memory.

\subsection{Local-to-Global Scene Memory}\label{sec:scene-memory}

Global attention simultaneously models two fundamentally different relationships: cross-camera correspondence within one timestamp and long-range temporal accumulation across timestamps. The former requires direct matching among a bounded set of synchronized views, whereas the latter requires retaining evidence as the sequence grows. We therefore explicitly decouple these two objectives.

\paragraph{Timestep-local interaction.}
Synchronized cameras observe the same instantaneous scene from different viewpoints, so their correspondence can be resolved locally in time. We therefore concatenate the $C$ camera streams at each timestep $t$ and allow them to exchange evidence through a residual self-attention layer,
\begin{equation}
    \mathbf{Z}_t=\mathrm{Concat}\bigl(\mathbf{X}_{t,1},\ldots,
    \mathbf{X}_{t,C}\bigr)\in\mathbb{R}^{CN\times D}.
\end{equation}
We then obtain $\widetilde{\mathbf{Z}}_t=\mathbf{Z}_t+\mathrm{MSA}(\mathrm{LN}(\mathbf{Z}_t))$. This bounded interaction resolves cross-camera correspondence while the observations still describe a common instant. It is applied independently at every timestep; in particular, no attention map is formed between different times.

\paragraph{TTT scene memory.}
Once synchronized evidence has been consolidated, the remaining problem is no longer direct correspondence but long-range accumulation. We therefore concatenate the groups into a write stream $\mathbf{S}=\mathrm{Concat}(\widetilde{\mathbf{Z}}_1,\ldots,\widetilde{\mathbf{Z}}_T)$ and use it to adapt scene-specific fast weights $\boldsymbol{\Theta}$. These fast weights serve as the memory state: they start from a learned initialization and absorb the current scene inside one differentiable forward pass, rather than through iterative per-scene optimization.

Following TTT layers~\cite{sun2024learning}, the memory state parameterizes a gated predictor
\begin{equation}
    h(\mathbf{x};\boldsymbol{\Theta})=\bigl(\mathrm{SiLU}(\mathbf{x}\mathbf{W}_0)
    \odot\mathbf{x}\mathbf{W}_2\bigr)\mathbf{W}_1.
\end{equation}

The complete source stream produces key and value matrices $\mathbf{K}^{(S)}$ and $\mathbf{V}^{(S)}$, together with positive token-dependent write-rate vectors $\boldsymbol{\eta}^{(S)}=\{\boldsymbol{\eta}_0^{(S)},\boldsymbol{\eta}_1^{(S)},\boldsymbol{\eta}_2^{(S)}\}$ for the three fast-weight matrices. In our full-scan formulation, they update the fast weights once per TTT layer:
\begin{equation}
    \boldsymbol{\Theta}^{(S)}=\mathrm{Norm}\bigl(
    \boldsymbol{\Theta}_0+\mathcal{U}(\mathbf{K}^{(S)},\mathbf{V}^{(S)},
    \boldsymbol{\eta}^{(S)};\boldsymbol{\Theta}_0)
    \bigr),
    \label{eq:ttt-full-update}
\end{equation}
where $\mathcal{U}$ is the Newton--Schulz-normalized, token-weighted negative-gradient write for a key--value association objective, and $\mathrm{Norm}$ restores each fast-weight matrix's initial norm. After the source stream has been written, ray-conditioned queries aligned with the source image grid read the adapted memory as $\mathbf{y}_i=h(\mathbf{q}_i;\boldsymbol{\Theta}^{(S)})$. The readouts $\mathbf{y}_i$ form Gaussian tokens aligned with the decoded image grid. In this decomposition, local attention determines which synchronized observations correspond, whereas the fast weights retain the resulting evidence across time. If timestep $t$ contains $L_t$ tokens, explicit attention costs $\sum_t O(L_t^2)$ instead of $O((\sum_t L_t)^2)$. With a fixed camera rig and token resolution, the sequence-axis cost grows linearly with the number of timesteps.

\begin{figure*}[!t]
\captionsetup{skip=5pt}
\centering
\includegraphics[width=\textwidth]{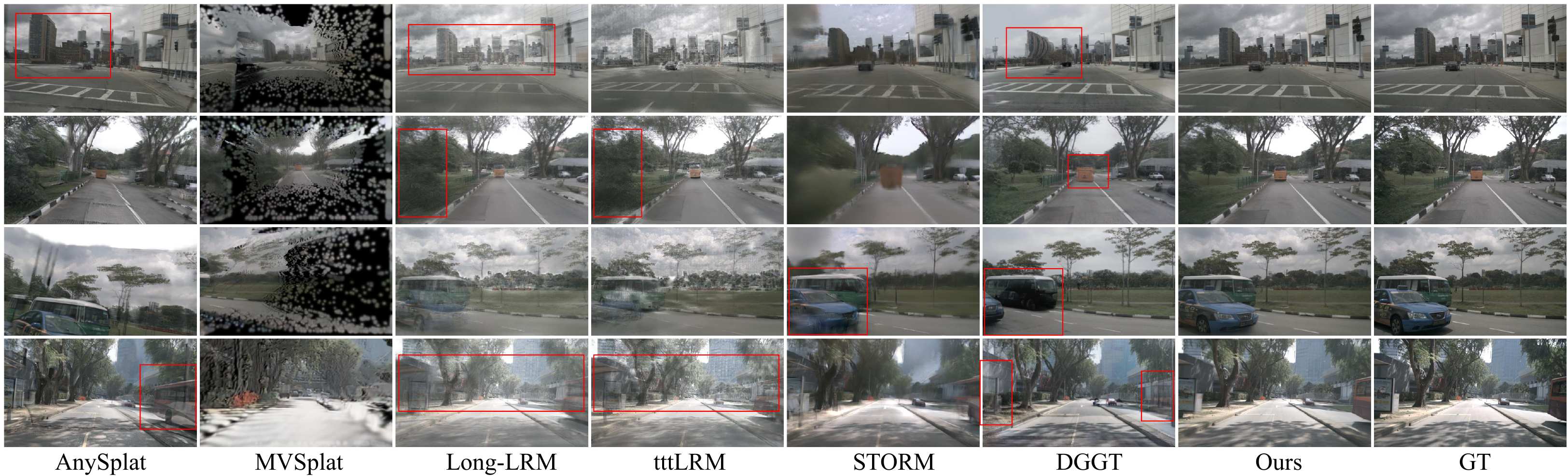}
\captionof{figure}{\textbf{Qualitative comparison on nuScenes.} TTT-Drive preserves sharper vehicle contours and coherent road, tree, and building structures, reducing the ghosting and blur visible in competing methods. Zoom in for details.}
\label{fig:nuscenes_render}
\end{figure*}

\subsection{Dynamic-Aware Gaussian Modeling}\label{sec:dynamic-modeling}

Long-range memory aggregates evidence as though it were anchored to fixed world locations, producing duplicated geometry or temporal trails when an actor is observed at different positions. We therefore decode the grid-aligned memory readouts into per-pixel Gaussian parameters while preserving each primitive's association with its source pixel.

We formulate object-motion cues through a source-agnostic specification. For actor $k$ at source time $\tau$, the cue is
\begin{equation}
    \mathcal{C}_{k,\tau}=\left(
    \{\mathcal{R}_{k,\tau,c}\}_{c=1}^{C},\mathbf{v}_k\right),
    \label{eq:object-motion-cue}
\end{equation}
where the cue is indexed by persistent track identity $k$, $\mathcal{R}_{k,\tau,c}$ is a coarse image-space support in camera $c$, and $\mathbf{v}_k$ is the actor's translational velocity in world coordinates. This minimal specification encodes only object association, approximate spatial support, and displacement; it does not require an exact mask or a complete object model.

The spatial component of the cue separates the decoded representation into static and dynamic primitives. We treat actor $k$ as dynamic when $\lVert\mathbf{v}_k\rVert>\tau_v$. In source image $(\tau,c)$, primitives whose source pixels lie inside $\mathcal{R}_{k,\tau,c}$ form $\mathcal{G}_{\mathrm{dyn}}^{k,\tau}$; all remaining primitives form $\mathcal{G}_{\mathrm{sta}}$. Because the decoder preserves source-pixel association, this assignment uses the coarse support without additional 3D segmentation.

\paragraph{Motion-aware Gaussian propagation.}
The support component of $\mathcal{C}_{k,\tau}$ identifies which primitives may move; its velocity component determines where they should appear at the requested time. For target time $t$, we retain all static primitives and dynamic primitives from the two globally nearest source timestamps, denoted by $\mathcal{S}(t)$ and defined in Appendix. We translate each selected dynamic center from its own source time $\tau$; static primitives remain fixed:
\begin{equation}
\boldsymbol{\mu}_j(t)=\boldsymbol{\mu}_j(\tau)+\mathbf{v}_k(t-\tau),
    \qquad \mathcal{G}_j\in\mathcal{G}_{\mathrm{dyn}}^{k,\tau},
    \quad \tau\in\mathcal{S}(t).
\end{equation}
Only the centers are propagated; the decoded appearance, opacity, scale, and orientation remain unchanged. Because propagation starts from nearby observations, the actual interval is short, over which object translation dominates while geometry and appearance remain locally stable. Crucially, Eq.~\eqref{eq:object-motion-cue} is agnostic to how the cues are obtained: its support, identity, and velocity can be instantiated from dataset-provided annotations (\emph{GT Cues}) or estimated from source observations using detection, segmentation, and optical-flow correspondences (\emph{Estimated Cues}). Both cue settings drive the same static--dynamic decomposition and motion propagation, and both use the two-nearest-timestamp selection rule defined in Appendix.

\subsection{Dynamic-Focused Training}\label{sec:dynamic-training}

Motion propagation corrects \emph{where} an actor is rendered, but not how faithfully it is reconstructed. Because dynamic objects occupy only a small fraction of a driving image, a scene-wide objective is dominated by static background and can provide weak gradients precisely where propagation matters. We therefore align training with our dynamic representation: the same coarse supports form a training-only mask $\mathbf{M}_{\mathrm{dyn}}$ with per-pixel weights
\begin{equation}
    w(u)=1+\beta \mathbf{M}_{\mathrm{dyn}}(u), \qquad \beta>0.
\end{equation}
This reweighting restores the influence of moving actors in the scene objective $\mathcal{L}_{\mathrm{scene}}$, which combines photometric and perceptual appearance supervision, relative-depth geometry supervision, and opacity sparsity. We weight the photometric and depth residuals by $w$ and add a masked perceptual comparison.

Region reweighting alone, however, treats target frames independently and retains an opacity prior biased toward the much larger static set. We therefore complement it with three dynamic-focused terms,
\begin{equation}
    \mathcal{L}=\mathcal{L}_{\mathrm{scene}}
    +\lambda_{\mathrm{dyn}}\mathcal{L}_{\mathrm{dyn}}
    +\lambda_{\mathrm{warp}}\mathcal{L}_{\mathrm{warp}}
    +\lambda_{\mathrm{floor}}\mathcal{L}_{\mathrm{floor}}.
\end{equation}
Here, $\mathcal{L}_{\mathrm{dyn}}$ directly reinforces reconstruction inside moving objects. $\mathcal{L}_{\mathrm{warp}}$ aligns adjacent targets using the estimated motion and pairs frames only within the same camera stream, preventing viewpoint changes from being mistaken for temporal inconsistency. Finally, $\mathcal{L}_{\mathrm{floor}}$ prevents opacity sparsity from prematurely removing the comparatively few dynamic Gaussians. Appendix gives full fast-weight, motion-cue, and loss details.

\section{Experiments}\label{sec:experiments}

\begin{figure*}[!t]
\setlength{\tabcolsep}{2.2pt}
\renewcommand{\arraystretch}{0.92}
\scriptsize
\input{table/nuscenes}
\end{figure*}

\subsection{Experimental Settings}

\paragraph{Datasets.}
We conduct experiments on three large-scale autonomous driving datasets. nuScenes~\cite{caesar2020nuscenes} provides 20-second urban driving sequences captured by synchronized surround-view cameras, together with calibrated camera parameters and 3D object annotations. We use its standard split with 700 training and 150 validation sequences as our main benchmark. To evaluate cross-dataset generalization under different sensor layouts and driving environments, we additionally perform zero-shot evaluation on the Waymo Open Dataset~\cite{sun2020scalability} and Argoverse 2~\cite{wilson2023argoverse}. Waymo provides 20-second driving segments captured by five cameras and LiDAR across diverse locations and traffic conditions, together with calibrated sensor poses and 3D object tracks. Argoverse 2 contains large-scale multi-sensor driving logs with synchronized camera imagery and 3D annotations, providing a complementary test of transfer across cities, sensor configurations, and driving conditions.

\suppressfloats[t]
\begin{table}[t]
\centering
\captionof{table}{\textbf{Input-view scaling at a fixed horizon.} All settings use the same 16s horizon and evaluation views.}
\label{tab:input-view-scaling}
\vspace{-2pt}
\scriptsize
\setlength{\tabcolsep}{3pt}
\resizebox{\linewidth}{!}{%
\begin{tabular}{lcccccc}
\toprule
\multirow{2}{*}{\textbf{Input Views}} & \multicolumn{3}{c}{\textbf{Full Image}} & \multicolumn{3}{c}{\textbf{Dynamic Region}} \\
\cmidrule(lr){2-4} \cmidrule(lr){5-7}
 & PSNR $\uparrow$ & SSIM $\uparrow$ & LPIPS $\downarrow$ & PSNR $\uparrow$ & SSIM $\uparrow$ & LPIPS $\downarrow$ \\
\midrule
12 & 20.30 & 0.579 & 0.366 & 17.28 & 0.377 & 0.368 \\
24 & 22.41 & 0.649 & 0.281 & 18.72 & 0.467 & 0.302 \\
48 & 23.84 & 0.700 & 0.228 & 19.59 & 0.524 & 0.263 \\
96 & \textbf{24.63} & \textbf{0.727} & \textbf{0.206} & \textbf{20.30} & \textbf{0.564} & \textbf{0.251} \\
\bottomrule
\end{tabular}%
}

\end{table}
\begin{figure*}[t]
\captionsetup{skip=5pt}
\centering
\begin{minipage}[t]{0.485\textwidth}
\centering
\includegraphics[width=\linewidth]{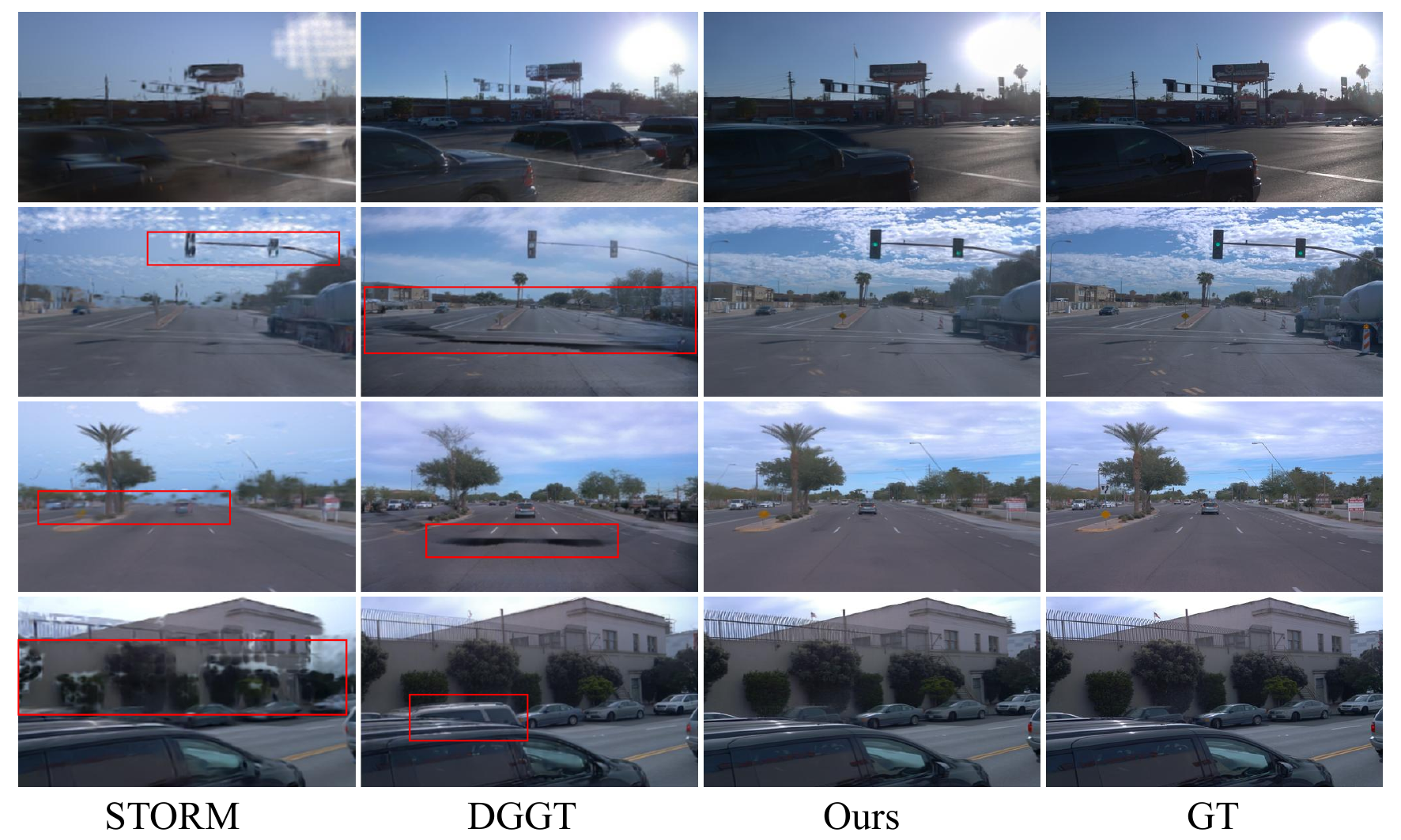}
\captionof{figure}{\textbf{Qualitative results on Waymo.} TTT-Drive retains crisp vehicle silhouettes, traffic signals, and road boundaries, producing renderings closer to the ground truth.}
\label{fig:waymo_render}
\vspace{4mm}
\setlength{\tabcolsep}{3pt}
\captionof{table}{\textbf{Reconstruction results on Waymo.} Our model is trained on nuScenes without target-dataset fine-tuning.}
\label{tab:waymo_zero_shot}
\vspace{2pt}
\resizebox{\linewidth}{!}{%
\begin{tabular}{lcccccc}
\toprule
\multirow{2}{*}{\textbf{Method}} & \multicolumn{3}{c}{\textbf{Full Image}} & \multicolumn{3}{c}{\textbf{Dynamic Region}} \\
\cmidrule(lr){2-4} \cmidrule(lr){5-7}
 & PSNR $\uparrow$ & SSIM $\uparrow$ & LPIPS $\downarrow$ & PSNR $\uparrow$ & SSIM $\uparrow$ & LPIPS $\downarrow$ \\
\midrule
STORM          & 23.16 & 0.692 & 0.291 & 20.47 & 0.503 & 0.362 \\
DGGT           & 20.97 & 0.643 & 0.279 & 19.06 & 0.469 & 0.327 \\
\midrule[0.3pt]
\textbf{Ours (Estimated Cues)} & \textbf{25.87} & \textbf{0.780} & \textbf{0.161} & \textbf{20.65} & \textbf{0.582} & \textbf{0.237} \\
\textbf{Ours (GT Cues)} & 25.78 & 0.777 & 0.163 & 20.14 & 0.555 & 0.259 \\
\bottomrule
\end{tabular}%
}

\end{minipage}\hfill
\begin{minipage}[t]{0.485\textwidth}
\centering
\includegraphics[width=\linewidth]{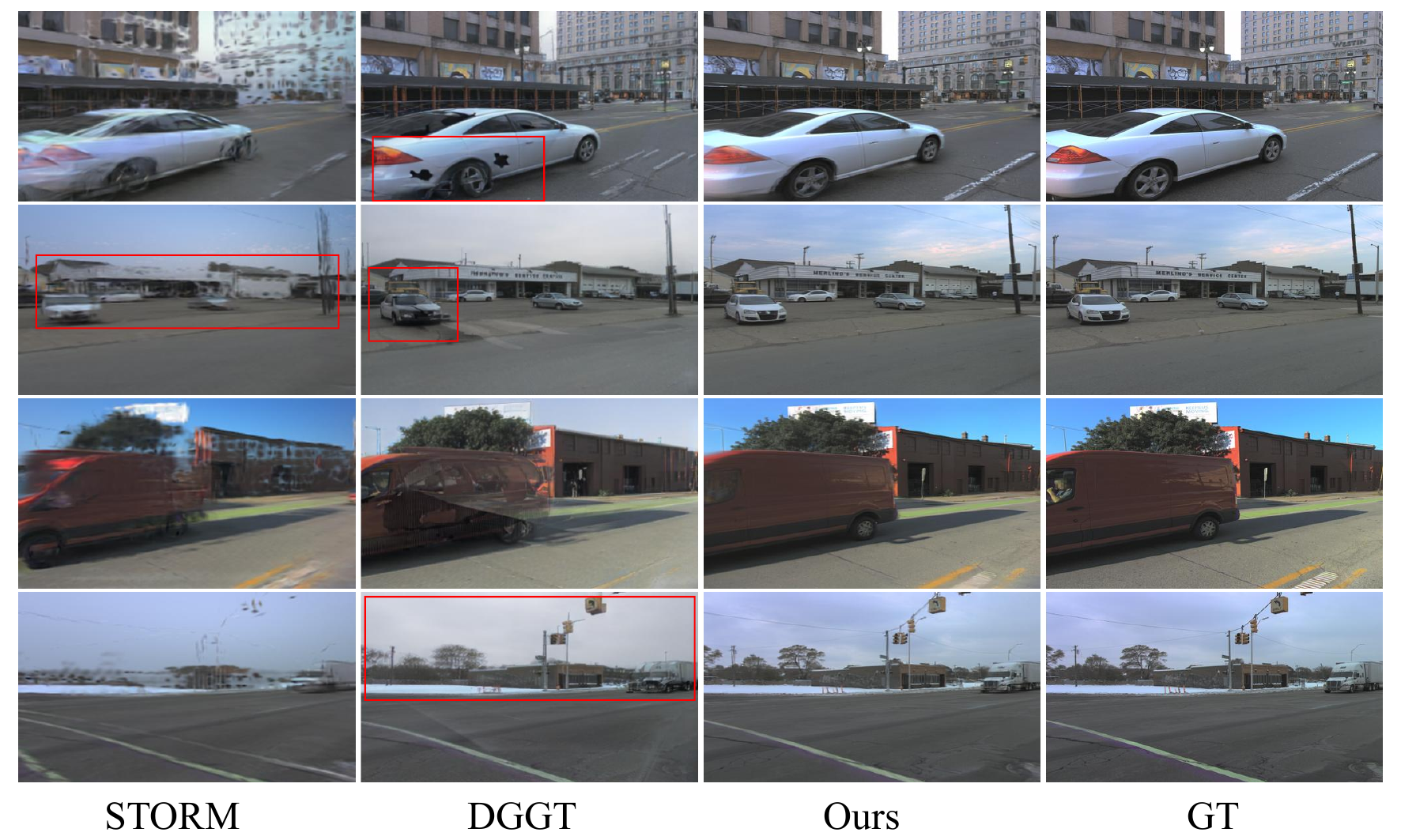}
\captionof{figure}{\textbf{Qualitative results on Argoverse 2.} TTT-Drive renders moving cars and surrounding storefronts, trees, and road markings with cleaner boundaries and less blur.}
\label{fig:argoverse2_render}
\vspace{4mm}
\setlength{\tabcolsep}{3pt}
\captionof{table}{\textbf{Reconstruction results on Argoverse 2.} Our model is trained on nuScenes without target-dataset fine-tuning.}
\label{tab:argoverse2}
\vspace{2pt}
\resizebox{\linewidth}{!}{%
\begin{tabular}{lcccccc}
\toprule
\multirow{2}{*}{\textbf{Method}} & \multicolumn{3}{c}{\textbf{Full Image}} & \multicolumn{3}{c}{\textbf{Dynamic Region}} \\
\cmidrule(lr){2-4} \cmidrule(lr){5-7}
 & PSNR $\uparrow$ & SSIM $\uparrow$ & LPIPS $\downarrow$ & PSNR $\uparrow$ & SSIM $\uparrow$ & LPIPS $\downarrow$ \\
\midrule
STORM          & 17.58 & 0.559 & 0.503 & 17.07 & 0.381 & 0.601 \\
DGGT           & 16.91 & 0.512 & 0.402 & 16.23 & 0.321 & 0.378 \\
\midrule[0.3pt]
\textbf{Ours (Estimated Cues)} & \textbf{23.26} & 0.775 & \textbf{0.171} & 20.18 & 0.624 & 0.205 \\
\textbf{Ours (GT Cues)} & 23.21 & \textbf{0.778} & 0.173 & \textbf{20.84} & \textbf{0.662} & \textbf{0.189} \\
\bottomrule
\end{tabular}%
}

\end{minipage}
\end{figure*}

Following DriveStudio~\cite{chen2025omnire} and DGGT~\cite{chen2025dggt}, we convert nuScenes into a 10Hz version. This corrects occasional cross-camera frame-count misalignment and yields temporally consistent clips for long-horizon reconstruction.

\paragraph{Implementation Details.}
We process the three front-facing cameras at a resolution of $288 \times 512$ during training and evaluation. Our backbone architecture comprises 24 blocks with a hidden dimension of 768 and a patch size of 8. Before memory adaptation, patch tokens from the three synchronized views at each timestep are jointly refined by one multi-head self-attention layer. The resulting timestep groups are then consumed by the full-scan TTT scene-memory backbone, whose blocks combine image-level spatial refinement, fast-weight mixing, and token-wise MLPs. The TTT fast-weight GLU uses an expansion ratio of 4 and 5 normalization iterations for stable memory dynamics.

We initialize the scene-memory backbone with pretrained tttLRM weights~\cite{wang2026tttlrm} to leverage transferable 3D geometric representations and accelerate convergence; the complete architecture is then optimized end to end.

\paragraph{Sampling Protocol.}
For both training and evaluation, we follow STORM~\cite{yang2025storm} and DGGT~\cite{chen2025dggt} and sample input frames at 0.5-second intervals. During training, the input duration is randomly sampled from 2s to 16s, exposing the model to variable-length contexts. Target views are held out from the input context.

At test time, we evaluate 2s, 4s, 8s, and 16s video intervals. Sampling three front-facing cameras every 0.5 seconds gives 4, 8, 16, and 32 timestamps, or 12, 24, 48, and 96 source views. All non-source views within each interval are evaluation targets. Thus, increasing duration expands the reconstruction extent rather than adding context for fixed targets. Tables~\ref{tab:nuscenes-full} and~\ref{tab:nuscenes-dynamic} report full-image and dynamic-region metrics across all four horizons; the zero-shot evaluations in Tables~\ref{tab:waymo_zero_shot} and~\ref{tab:argoverse2} use the 2s (12-view) setting, while the efficiency evaluation in Figure~\ref{fig:efficiency} uses the same protocol at 8s (48 views).

\paragraph{Motion Cues.}
We evaluate two cue sources with the same reconstruction model. GT Cues use dataset-provided object annotations, while Estimated Cues are obtained at inference from the source observations using external modules to estimate object support and motion. The specific cue estimators can vary; implementation details are provided in Appendix.

\paragraph{Dynamic Regions and Metrics.}
We report PSNR, SSIM~\cite{wang2004ssim}, and LPIPS~\cite{zhang2018lpips} on both full images and dynamic regions. Following prior driving-scene reconstruction protocols~\cite{yang2025storm,chen2025dggt}, dynamic-region metrics are computed over the union of dataset-provided boxes whose annotated velocity exceeds $0.5$ m/s. These masks are applied only after rendering to make evaluation repeatable and are not inference inputs for Estimated Cues. All inference results are measured on a single NVIDIA A100 80GB GPU. Detailed cue instantiations, loss weights, and regularization hyperparameters are provided in Appendix.

\subsection{Comparisons and Analysis}

We compare with representative feed-forward baselines, including AnySplat~\cite{jiang2025anysplat}, DepthSplat~\cite{xu2025depthsplat}, MVSplat~\cite{chen2024mvsplat}, Long-LRM~\cite{chen2025longlrm}, tttLRM~\cite{wang2026tttlrm}, STORM~\cite{yang2025storm}, and DGGT~\cite{chen2025dggt}. We use the code and released weights from each method's official repository and evaluate all methods under the same A100 80GB memory budget.

\paragraph{Long-Horizon Reconstruction.}
Tables~\ref{tab:nuscenes-full} and~\ref{tab:nuscenes-dynamic} evaluate progressively longer, distinct reconstruction intervals rather than adding sources around fixed targets. With GT Cues, full-image PSNR decreases from 26.44 dB at 2s to 24.63 dB at 16s, while dynamic-region PSNR decreases from 21.61 to 20.30 dB. At 16s, these remain above DGGT's 18.98 full-image and 16.68 dynamic-region PSNR. Estimated Cues show the same horizon trend, reaching 24.13 full-image and 18.77 dynamic-region PSNR at 16s. These results indicate that reconstruction quality remains strong as the observed extent, ego-motion, and object displacement grow.

Figure~\ref{fig:nuscenes_render} explains these quantitative gaps. Baselines such as STORM and DGGT exhibit pronounced ghosting and motion blur around moving vehicles, often contaminating nearby road and building regions. In contrast, \method reconstructs sharper vehicle geometry and more continuous backgrounds. Scalability also separates the methods: several baselines become OOM at 48 or 96 views, whereas \method remains feasible and maintains strong full-image and dynamic-region quality throughout all horizons. With GT Cues, full-image PSNR drops by 1.81 dB from 2s to 16s, compared with 7.36 dB for tttLRM; dynamic-region PSNR drops by 1.31 dB. These demonstrate that TTT-Drive consistently achieves superior reconstruction quality across increasingly longer temporal horizons, while maintaining strong performance as the reconstruction interval expands.

\paragraph{Input-View Scaling at a Fixed Temporal Horizon.}
To isolate how effectively the TTT scene memory uses additional observations, we fix the 16-second reconstruction horizon and held-out evaluation views, varying only the temporal sampling density of the inputs. As shown in Table~\ref{tab:input-view-scaling}, increasing the input from 12 to 96 views consistently improves all six full-image and dynamic-region metrics. Full-image PSNR rises from 20.30 to 24.63 dB, while dynamic-region PSNR rises from 17.28 to 20.30 dB. These gains show that the memory integrates denser multi-view evidence over the same scene extent.

\paragraph{Cross-Dataset Evaluation.}
Tables~\ref{tab:waymo_zero_shot} and~\ref{tab:argoverse2} report results on Waymo and Argoverse 2 under the 2-second, 12-view protocol. Our nuScenes model is evaluated on both datasets without target-dataset fine-tuning. Baselines use official checkpoints and evaluation code; STORM uses its Waymo-trained checkpoint because no nuScenes-trained checkpoint is available. On Waymo, Estimated Cues achieve 25.87 full-image and 20.65 dynamic-region PSNR, compared with 25.78 and 20.14 for GT Cues. On Argoverse 2, Estimated Cues achieve 23.26 full-image PSNR, while GT Cues achieve 20.84 dynamic-region PSNR. Both cue sources improve full-image quality over baselines on both datasets and dynamic-region quality on Argoverse 2. With Estimated Cues, our nuScenes-trained model even outperforms Waymo-trained STORM. Estimated Cues perform comparably to or better than GT Cues on several metrics, indicating robustness to cue-source changes under domain shift: they lead on all six Waymo metrics and on Argoverse 2 full-image PSNR and LPIPS, while GT Cues remain stronger on Argoverse 2 dynamic regions. We hypothesize that sparse dataset-provided dynamic annotations on Waymo provide less complete object support; inference-time detection, segmentation, and optical flow can recover denser support and motion from observed image displacements, which may explain this advantage. Qualitative results in Figures~\ref{fig:waymo_render} and~\ref{fig:argoverse2_render} show clearer vehicles and scene boundaries across different camera layouts, cities, and driving conditions.

\begin{figure}[t]
\captionsetup{skip=2pt}
\centering
\includegraphics[width=0.48\linewidth]{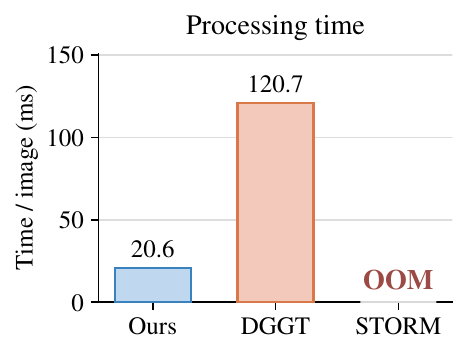}\hfill
\includegraphics[width=0.48\linewidth]{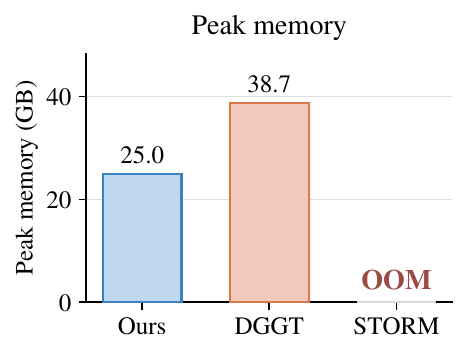}
\captionof{figure}{\textbf{Computational and memory efficiency on 8-second nuScenes sequences.} TTT-Drive reduces average processing time and peak GPU memory; STORM is OOM.}
\label{fig:efficiency}
\end{figure}

\paragraph{Robustness and Computational Efficiency.}
Across the three datasets and four nuScenes horizons, Tables~\ref{tab:nuscenes-full}, \ref{tab:nuscenes-dynamic}, \ref{tab:waymo_zero_shot}, and~\ref{tab:argoverse2} report both GT and Estimated Cues. Estimated Cues preserve much of the full-image and dynamic-region quality without dataset-provided object annotations at inference; dynamic regions show the larger gaps on nuScenes as the horizon grows. The added translation estimator is a lightweight fixed numerical stage and leaves the trained reconstruction model unchanged. On 8-second nuScenes sequences, Figure~\ref{fig:efficiency} reports 20.6 ms per output view and 25.0 GB peak memory, compared with DGGT's 120.7 ms and 38.7 GB. This is a $5.9\times$ speedup with 35.4\% less peak memory; STORM is OOM under the same A100 budget.

\begin{table}[t]
\centering
\setlength{\tabcolsep}{3pt}
\renewcommand{\arraystretch}{1.35}
\captionof{table}{\textbf{Component ablations on nuScenes 16s horizon.} Dynamic modeling, Local-to-Global Scene Memory, and dynamic-focused supervision provide complementary gains.}
\label{tab:ablation_study}
\vspace{-2pt}
\resizebox{\linewidth}{!}{%
\begin{tabular}{lcccccc}
\toprule
\multirow{2}{*}{\textbf{Variant}} & \multicolumn{3}{c}{\textbf{Full Image}} & \multicolumn{3}{c}{\textbf{Dynamic Region}} \\
\cmidrule(lr){2-4} \cmidrule(lr){5-7}
 & PSNR $\uparrow$ & SSIM $\uparrow$ & LPIPS $\downarrow$ & PSNR $\uparrow$ & SSIM $\uparrow$ & LPIPS $\downarrow$ \\
\midrule
\textbf{Ours (Full Model)} & \textbf{24.63} & 0.727 & \textbf{0.206} & \textbf{20.30} & \textbf{0.564} & \textbf{0.251} \\
\midrule
w/o Scene Memory & 21.13 & 0.612 & 0.305 & 18.62 & 0.457 & 0.337 \\
w/o Dyn. Modeling           & 22.35 & 0.662 & 0.314 & 19.67 & 0.502 & 0.307 \\
w/o Dyn. supervision           & 24.50 & \textbf{0.728} & 0.212 & 19.70 & 0.547 & 0.271 \\
\bottomrule
\end{tabular}%
}

\end{table}

\subsection{Ablation Studies}
Table~\ref{tab:ablation_study} ablates the components active in our final configuration. Removing Local-to-Global Scene Memory causes the largest PSNR, SSIM, and dynamic-region LPIPS degradations, while removing dynamic modeling causes the largest full-image LPIPS increase. Dynamic modeling and dynamic-focused supervision provide complementary gains.

\paragraph{Local-to-Global Scene Memory.}
Removing Local-to-Global Scene Memory lowers full-image PSNR from 24.63 to 21.13 dB and dynamic-region PSNR from 20.30 to 18.62 dB. Full-image SSIM decreases from 0.727 to 0.612, while dynamic-region SSIM decreases from 0.564 to 0.457. LPIPS increases from 0.206 to 0.305 on full images and from 0.251 to 0.337 on dynamic regions. The consistent decline across both image regions and all three metrics shows that this component is important for retaining scene-wide quality as well as the appearance of moving objects.

\paragraph{Dynamic modeling.}
Removing dynamic modeling and treating all Gaussians as static reduces full-image PSNR from 24.63 to 22.35 dB and dynamic-region PSNR from 20.30 to 19.67 dB. Full-image SSIM falls from 0.727 to 0.662, while dynamic-region SSIM drops from 0.564 to 0.502. LPIPS increases from 0.206 to 0.314 on full images and from 0.251 to 0.307 on dynamic regions. Notably, the larger full-image degradation suggests that treating moving objects as static leaves outdated geometry at previous locations, causing persistent ghosting in background regions beyond the current dynamic masks. This highlights the importance of explicit dynamic modeling for preserving both moving objects and static scene consistency.

\paragraph{Dynamic-focused supervision.}
Removing dynamic-focused training components reduces full-image PSNR from 24.63 to 24.50 dB, while dynamic-region PSNR drops from 20.30 to 19.70 dB. Full-image SSIM changes slightly, from 0.727 to 0.728, whereas dynamic-region SSIM falls from 0.564 to 0.547. LPIPS increases from 0.206 to 0.212 on full images and from 0.251 to 0.271 on dynamic regions. This pattern shows that dynamic-focused supervision mainly benefits moving regions, where direct reconstruction and temporal consistency signals help preserve appearance; it complements explicit dynamic modeling during training without requiring additional inference inputs.

\section{Conclusion}\label{sec:conclusion}

We presented \method, a feed-forward framework for long-horizon, multi-camera dynamic urban reconstruction. Its local-to-global hierarchy fuses synchronized cameras within timestep groups and accumulates them in a TTT scene memory, enabling cross-camera reasoning without global spatiotemporal attention. Dynamic Gaussians are propagated from source-agnostic motion cues requiring only approximate spatial support and displacement. Estimated Cues preserve much of the reconstruction quality without requiring dataset-provided annotations at inference. Results on nuScenes, Waymo, and Argoverse 2 demonstrate quality, scalability, and cross-dataset generalization.

\paragraph{Limitation.} Very small or partially occluded dynamic objects remain challenging because they provide limited visual evidence for segmentation and cross-frame association. Localization errors can therefore blend their reconstructed geometry with the background and soften object details.

{\small
\bibliographystyle{ieeenat_fullname}
\bibliography{references}
}

\clearpage
\appendix
\renewcommand{\theHfigure}{\Alph{section}.\arabic{figure}}
\renewcommand{\theHtable}{\Alph{section}.\arabic{table}}
\setcounter{table}{0}
\setcounter{figure}{0}
\setcounter{section}{0}
\renewcommand{\thetable}{\Alph{table}}
\renewcommand{\thefigure}{\Alph{figure}}
\renewcommand{\thesection}{\Alph{section}}

\section{More Qualitative Results and Analysis}\label{app:more-visual-comparisons}
\begin{figure*}[t]
    \centering
    \includegraphics[width=\textwidth]{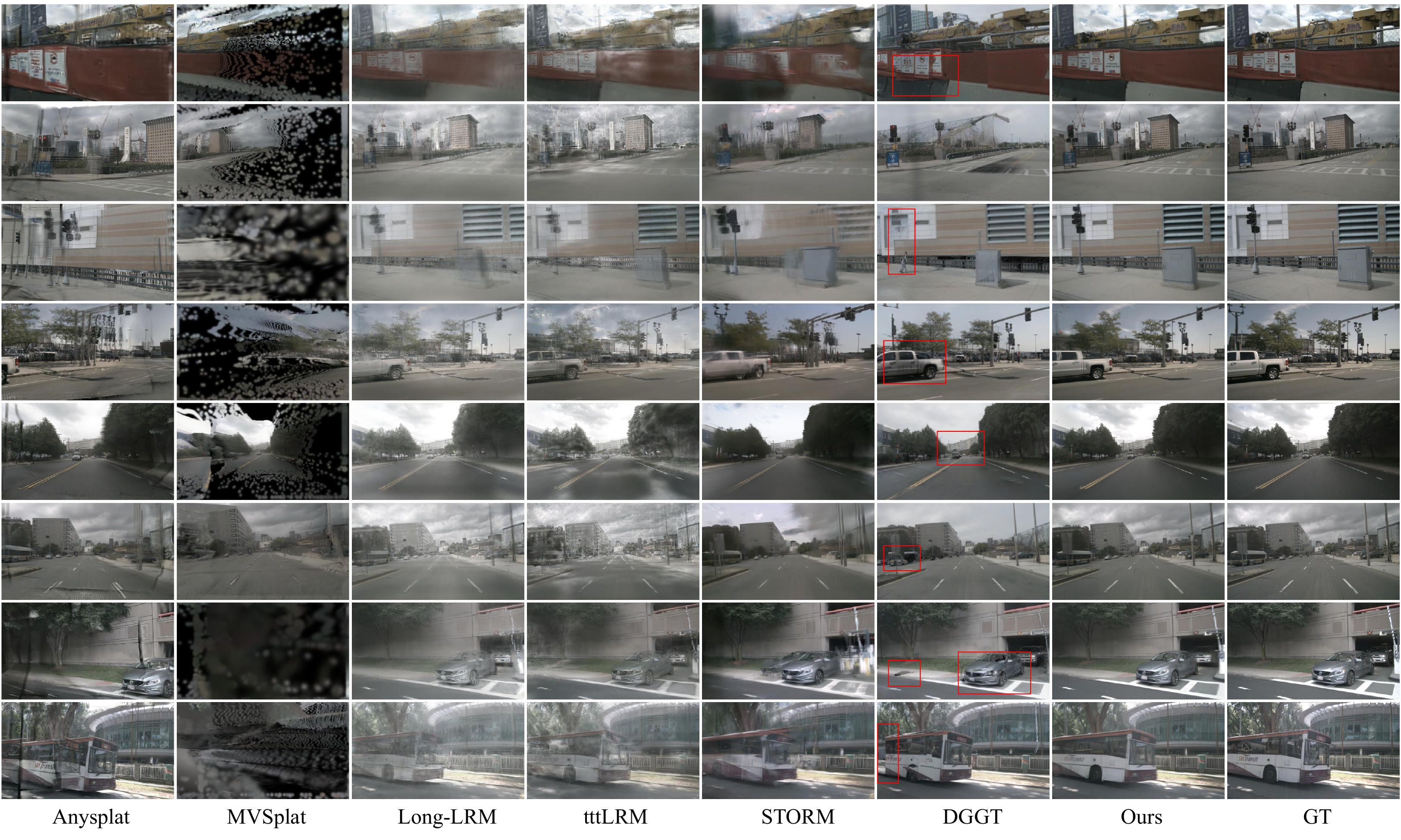}
    \caption{\textbf{Additional qualitative comparisons on nuScenes.} Columns show AnySplat, MVSplat, Long-LRM, tttLRM, STORM, DGGT, \method(Ours), and the ground truth from left to right. Zoom in for details.}
    \label{fig:more-nuscenes}
\end{figure*}

\begin{figure*}[t]
    \centering
    \begin{minipage}[t]{0.49\textwidth}
        \centering
        \includegraphics[width=\linewidth]{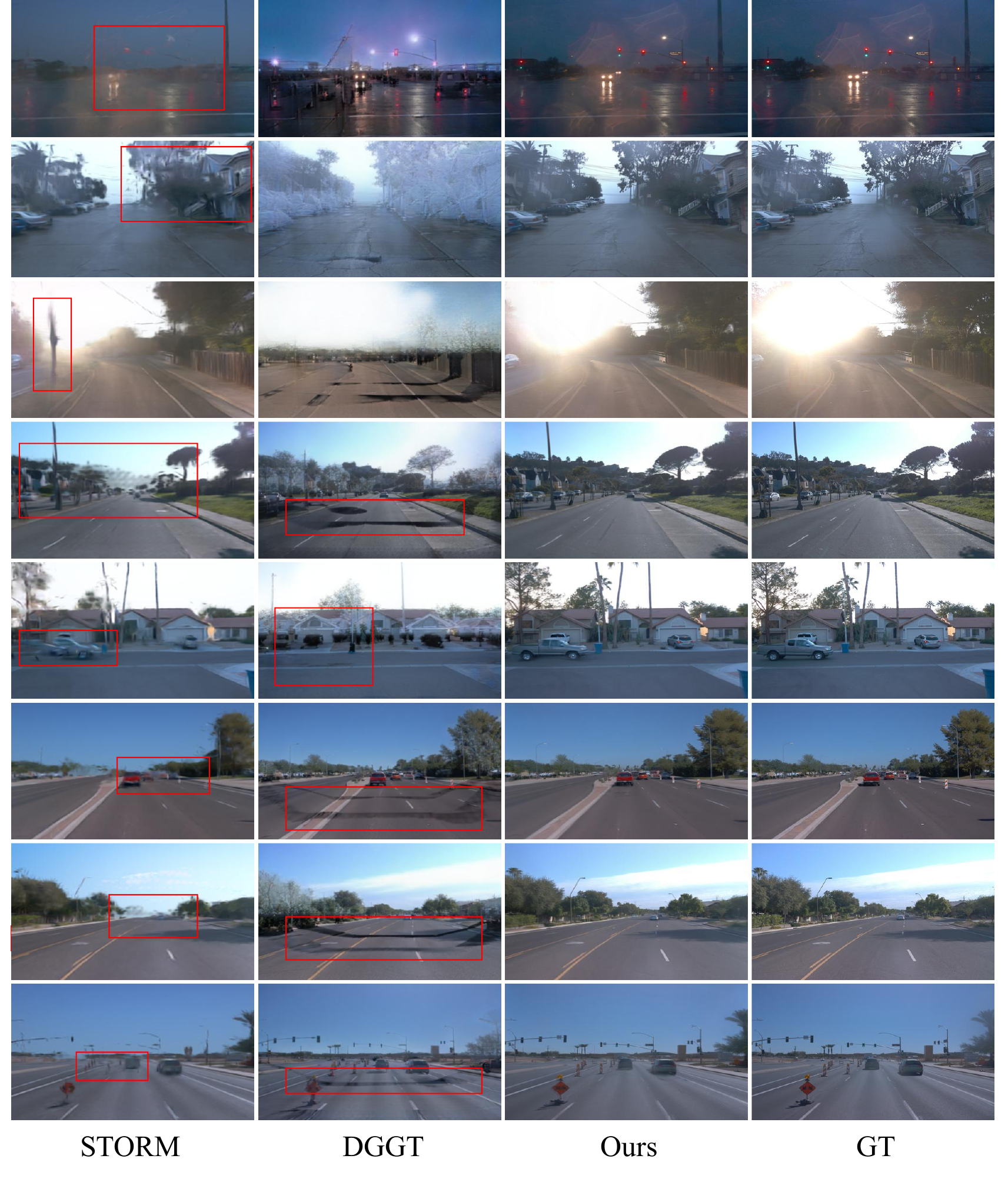}
        \textbf{(a) Waymo}
    \end{minipage}\hfill
    \begin{minipage}[t]{0.49\textwidth}
        \centering
        \includegraphics[width=\linewidth]{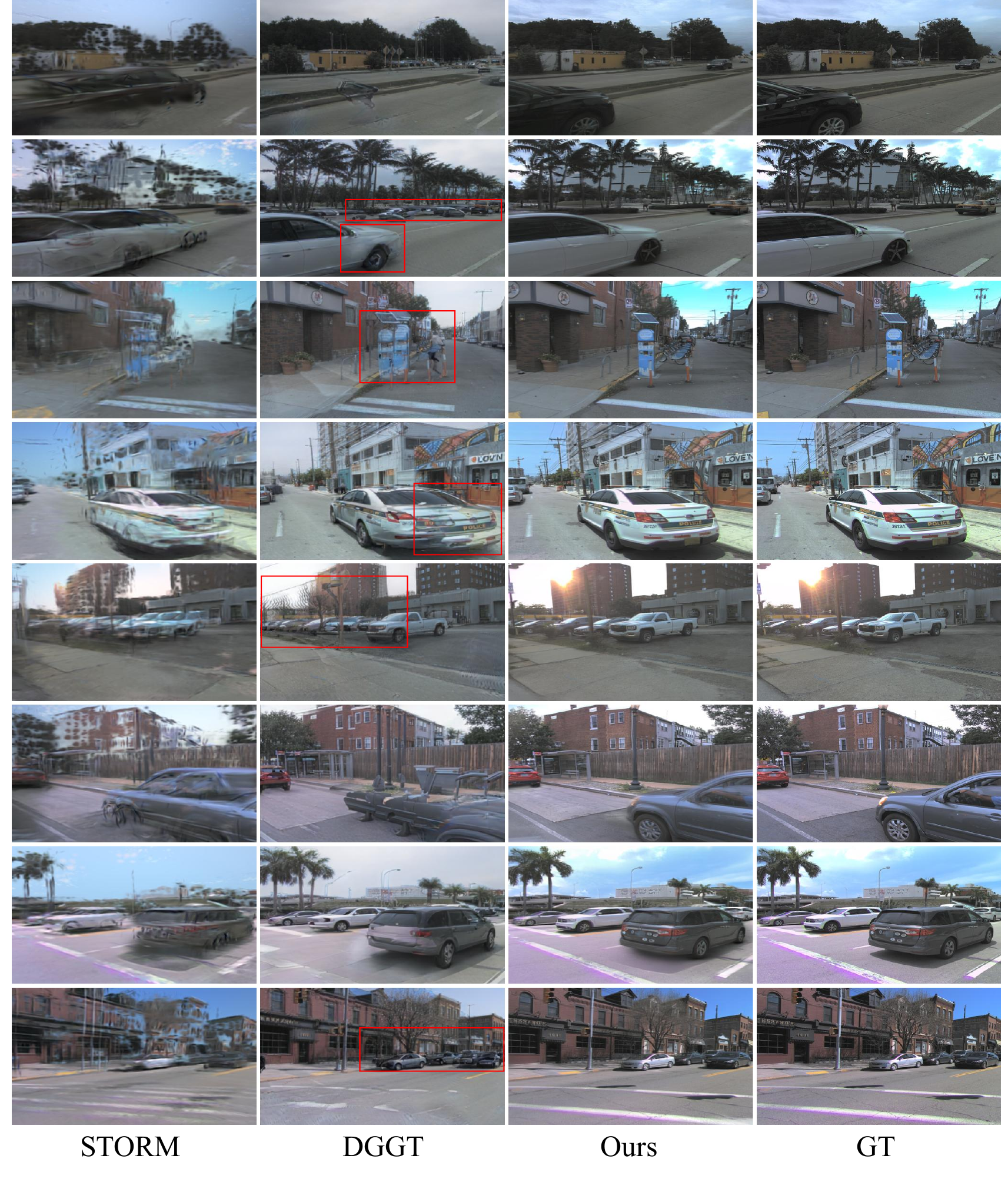}
        \textbf{(b) Argoverse 2}
    \end{minipage}
    \caption{\textbf{Additional cross-dataset qualitative comparisons.} Our model is trained on nuScenes and evaluated on (a) Waymo and (b) Argoverse 2 without target-dataset fine-tuning. Baseline checkpoints follow official releases; STORM uses its Waymo-trained checkpoint. Columns in each panel show STORM, DGGT, \method, and the ground truth from left to right. Red boxes included in the baseline panels highlight representative failure regions. Zoom in for details.}
    \label{fig:more-cross-dataset}
\end{figure*}

We provide additional qualitative comparisons on nuScenes in Figure~\ref{fig:more-nuscenes} and on Waymo and Argoverse 2 in Figure~\ref{fig:more-cross-dataset}. These examples cover diverse traffic densities, viewpoints, illumination, and weather conditions. They complement the aggregate full-image and dynamic-region metrics in the main paper; the quantitative comparison distinguishes GT Cues from Estimated Cues.

As shown in Figure~\ref{fig:more-nuscenes}, several baselines accumulate observations into duplicated contours or translucent trails, which are especially visible around vehicles, buses, poles, traffic lights, and construction barriers. These artifacts also spill into nearby static regions, softening lane boundaries and building edges. In comparison, \method produces more compact object silhouettes and cleaner separation between foreground actors and the background. It also retains thin structures and distant scene layout more consistently across the varied urban views, while remaining visually close to the ground truth.

Across the nuScenes examples, errors follow three recurring patterns: misaligned observations leave translucent copies along the motion direction; these residuals contaminate nearby road markings, curbs, fences, and facades; and small displacements can erase distant or slender structures. By rendering dynamic actors near the requested target time, \method suppresses both duplication and background spillover. The gain is therefore visible not only inside moving actors, but also in cleaner occlusion boundaries and more stable static geometry.

Figure~\ref{fig:more-cross-dataset} shows the cross-dataset performance of our nuScenes-trained model, evaluated without target-dataset fine-tuning. Baseline results use officially released checkpoints; STORM uses its Waymo-trained checkpoint, as no nuScenes-trained checkpoint is available. On Waymo, \method handles rainy night scenes, strong glare, and suburban roads without the broad smearing or stretched road artifacts visible in the baselines; moving vehicles, lane markings, and roadside structures remain well localized. On Argoverse 2, it preserves vehicle shape and placement across dense urban traffic, including close vehicles that occupy a large image area, while maintaining sharper facades, curbs, fences, and street furniture. The quantitative ranking depends on the cue setting and metric: Estimated Cues achieve the best results on all six Waymo metrics, whereas GT Cues yield the best dynamic-region results on Argoverse 2. On Waymo, GT Cues improve dynamic SSIM and LPIPS over STORM but have lower dynamic PSNR (20.14 versus 20.47 dB).

\FloatBarrier

\section{Implementation Details}\label{app:implementation-details}

\subsection{Training and Evaluation Sampling}\label{app:sampling}
NuScenes observations are organized as synchronized 10 Hz camera groups. We use the left, center, and right front-facing cameras in this fixed order. The sampling unit is a timestamp: every selected timestamp contributes all three views.

\paragraph{Source sampling.}
For a duration $H$ of 2, 4, 8, or 16 seconds, the corresponding half-open 10 Hz clip contains the raw timestamp indices
\begin{equation}
\begin{aligned}
    \mathcal{I}_H(s)&=\{s,s+1,\ldots,s+10H-1\},\\
    \mathcal{S}_H(s)&=\{s+5i\}_{i=0}^{K-1},\qquad K=2H.
\end{aligned}
    \label{eq:app-source-sampling}
\end{equation}
The stride of five raw frames gives a 0.5-second source interval. Expanding each timestamp across three cameras yields $3K\in\{12,24,48,96\}$ source images. During training, $H$ is sampled from $\{2,4,8,16\}$ and $s$ is sampled from all offsets for which $\mathcal{I}_H(s)$ is available. This exposes the same model to variable-length inputs.

Each source image provides RGB values and calibrated camera rays. Timestamp metadata groups synchronized views before memory adaptation, while the motion cues are used by the subsequent dynamic Gaussian module. Ray-conditioned source patches form the TTT write stream, and ray-conditioned Gaussian queries read the adapted fast weights without contributing additional writes.

\paragraph{Training supervision.}
Candidate target timestamps are the indices in $\mathcal{I}_H(s)\setminus\mathcal{S}_H(s)$. We divide the ordered candidate list into eight equal temporal strata and randomly choose one timestamp from each stratum. This avoids concentrating supervision near one end of a long interval. All three cameras at each chosen timestamp are used as rendering targets. For each target view, we use the RGB image for appearance supervision and the motion cues, including their coarse image-space supports, for the dynamic and temporal terms. A frozen Depth Anything V2 teacher supplies relative disparity on the source images (Sec.~\ref{app:training-objective}). Target images are never included in the fast-weight write stream.

Gaussian queries determine the primitives decoded from the adapted memory, whereas held-out target observations are used only to render and supervise the decoded Gaussian set. No target RGB value is supplied to the reconstruction backbone.

\paragraph{Evaluation targets.}
At evaluation, the duration $H$ and start offset are fixed for each clip, and the source set is again given by Eq.~\eqref{eq:app-source-sampling}. Every timestamp in $\mathcal{I}_H(s)\setminus\mathcal{S}_H(s)$ is used as a target rather than subsampling eight timestamps. The reconstruction model receives only the $3K$ source images; all remaining views are used for rendering and metric computation. Each of the four durations therefore evaluates a different temporal interval of increasing extent, rather than adding context to a fixed set of targets. For cross-dataset evaluation, our nuScenes-trained model uses the same 2-second, 12-view protocol stated in the main paper and is not fine-tuned on the target dataset. Baseline checkpoint provenance follows the official public releases; STORM is evaluated with its Waymo-trained checkpoint because no nuScenes-trained checkpoint is released. The fixed-horizon input-view scaling experiment is separate from this duration sweep: it keeps the 16-second interval and evaluation views fixed while varying source sampling density to obtain 12, 24, 48, or 96 input views.

\subsection{Fast-Weight Update and Gaussian Queries}\label{app:ttt-details}
Having fixed the roles of source and target views, we now detail how source tokens write scene evidence into the fast weights and how Gaussian queries read the resulting memory.
Let $\mathbf{S}\in\mathbb{R}^{L_S\times D}$ be the complete source-token stream after synchronized cameras have interacted within each timestep, and let $\mathbf{R}\in\mathbb{R}^{L_R\times D}$ be the ray-conditioned Gaussian-query stream. In one TTT layer, we concatenate them as $\mathbf{X}=[\mathbf{S};\mathbf{R}]$ and compute
\begin{equation}
\begin{aligned}
    \relax[\widetilde{\mathbf{Q}},\widetilde{\mathbf{K}},\mathbf{V}]
    &=\mathrm{SiLU}(\mathbf{X}\mathbf{W}_{qkv}),\\
    \mathbf{q}_i&=\frac{\widetilde{\mathbf{q}}_i}
    {\lVert\widetilde{\mathbf{q}}_i\rVert_2+\varepsilon_q},\qquad
    \mathbf{k}_i=\frac{\widetilde{\mathbf{k}}_i}
    {\lVert\widetilde{\mathbf{k}}_i\rVert_2+\varepsilon_q}.
\end{aligned}
    \label{eq:app-qkv}
\end{equation}
The normalization is applied independently to every token and head. Superscript $(S)$ denotes the first $L_S$ rows, which are the only rows allowed to write to memory. A second projection predicts three positive, token-dependent write rates,
\begin{equation}
    [\boldsymbol{\eta}_0,\boldsymbol{\eta}_1,\boldsymbol{\eta}_2]
    =\mathrm{softplus}(\mathbf{X}\mathbf{W}_{\eta}+b_{\eta}),
    \qquad \boldsymbol{\eta}_{\ell}>0.
    \label{eq:app-write-rates}
\end{equation}

The fast memory of a head is $\boldsymbol{\Theta}=\{\mathbf{W}_0,\mathbf{W}_1,\mathbf{W}_2\}$ and its gated predictor is
\begin{equation}
\begin{aligned}
    \mathbf{A}(\mathbf{Z})&=\mathbf{Z}\mathbf{W}_0,
    &\mathbf{B}(\mathbf{Z})&=\mathbf{Z}\mathbf{W}_2,\\
    \mathbf{H}(\mathbf{Z})&=\mathrm{SiLU}(\mathbf{A}(\mathbf{Z}))
    \odot\mathbf{B}(\mathbf{Z}),
    &h(\mathbf{Z};\boldsymbol{\Theta})&=\mathbf{H}(\mathbf{Z})\mathbf{W}_1.
\end{aligned}
\label{eq:app-fast-predictor}
\end{equation}
For source token $i$, define the key--value association loss
\begin{equation}
    \ell_i(\boldsymbol{\Theta})
    =-\left\langle h(\mathbf{k}^{(S)}_i;\boldsymbol{\Theta}),
    \mathbf{v}^{(S)}_i\right\rangle.
    \label{eq:app-assoc-loss}
\end{equation}
For each fast-weight matrix $\mathbf{W}_{\ell}$, the write operator sums token-weighted negative-gradient contributions,
\begin{equation}
    \mathbf{G}_{\ell}=-\sum_i\eta_{\ell,i}^{(S)}
    \nabla_{\mathbf{W}_{\ell}}\ell_i.
\end{equation}
The three learned rates gate the contributions to their corresponding matrices without implying that the resulting parameter-specific updates are the gradient of one shared weighted scalar objective. Evaluating these contributions at the learned initialization, define
\begin{equation}
\begin{aligned}
    \mathbf{A}^{(S)}&=\mathbf{K}^{(S)}\mathbf{W}_0,
    &\mathbf{B}^{(S)}&=\mathbf{K}^{(S)}\mathbf{W}_2,\\
    \mathbf{H}^{(S)}&=\mathrm{SiLU}(\mathbf{A}^{(S)})
    \odot\mathbf{B}^{(S)},\\
    \mathbf{D}_{H}^{(S)}&=\mathbf{V}^{(S)}\mathbf{W}_1^{\top},\\
    \mathbf{D}_{0}^{(S)}&=\mathrm{SiLU}'(\mathbf{A}^{(S)})
    \odot\mathbf{D}_{H}^{(S)}\odot\mathbf{B}^{(S)},\\
    \mathbf{D}_{2}^{(S)}&=\mathbf{D}_{H}^{(S)}
    \odot\mathrm{SiLU}(\mathbf{A}^{(S)}).
\end{aligned}
\label{eq:app-fast-intermediates}
\end{equation}
Here $\mathbf{D}_{H}^{(S)}$ propagates the value vectors through $\mathbf{W}_1$, while $\mathbf{D}_{0}^{(S)}$ additionally passes through the SiLU derivative and $\mathbf{D}_{2}^{(S)}$ through the activated gate. The three raw write matrices are
\begin{equation}
\begin{aligned}
    \mathbf{G}_{0}&=(\mathbf{K}^{(S)}\odot
    \boldsymbol{\eta}_{0}^{(S)})^{\top}\mathbf{D}_{0}^{(S)},\\
    \mathbf{G}_{1}&=(\mathbf{H}^{(S)}\odot
    \boldsymbol{\eta}_{1}^{(S)})^{\top}\mathbf{V}^{(S)},\\
    \mathbf{G}_{2}&=(\mathbf{K}^{(S)}\odot
    \boldsymbol{\eta}_{2}^{(S)})^{\top}\mathbf{D}_{2}^{(S)}.
\end{aligned}
\label{eq:app-raw-writes}
\end{equation}
Thus, each source token contributes an outer product, and its learned rate controls the strength of that association before contributions are summed over the entire stream.

Directly adding $\mathbf{G}_{\ell}$ makes the update magnitude sensitive to stream content. We therefore normalize its singular directions with a five-step Newton--Schulz iteration. For a raw write $\mathbf{G}$, transpose it temporarily if it has more rows than columns and initialize
\begin{equation}
    \mathbf{X}_0=\frac{\mathbf{G}}{\lVert\mathbf{G}\rVert_F+\varepsilon_{\mathrm{NS}}}.
\end{equation}
For $s=0,\ldots,4$, we compute
\begin{equation}
\begin{aligned}
    \mathbf{A}_s&=\mathbf{X}_s\mathbf{X}_s^{\top},\\
    \mathbf{X}_{s+1}&=a\mathbf{X}_s+
    \left(b\mathbf{A}_s+c\mathbf{A}_s^2\right)\mathbf{X}_s.
\end{aligned}
\label{eq:app-ns}
\end{equation}
Here, $a$, $b$, and $c$ are fixed coefficients of the odd quintic Newton--Schulz map $p(x)=ax+bx^3+cx^5$. They are not learned from the training data or adjusted across datasets, and the same five-step iteration is used in all experiments.
After restoring the original orientation, let $\mathcal{Z}(\mathbf{G})=\mathbf{X}_5$. The adapted weights are obtained by adding the normalized direction and restoring the column norms of the learned initialization:
\begin{equation}
\begin{aligned}
    \widetilde{\mathbf{W}}_{\ell}&=\mathbf{W}_{\ell}^{0}
    +\mathcal{Z}(\mathbf{G}_{\ell}),\\
    \mathbf{W}_{\ell}^{(S)}&=
    \widetilde{\mathbf{W}}_{\ell}\odot
    \frac{\lVert\mathbf{W}_{\ell}^{0}\rVert_{2,\mathrm{col}}}
    {\lVert\widetilde{\mathbf{W}}_{\ell}\rVert_{2,\mathrm{col}}+\varepsilon_w},
    \qquad \ell\in\{0,1,2\}.
\end{aligned}
\label{eq:app-fast-update}
\end{equation}
This separates the direction learned from the current scene from the scale learned during training. The full source stream forms one update span in every TTT layer. Both source and query tokens are then evaluated with $\boldsymbol{\Theta}^{(S)}$, but query tokens never contribute to Eqs.~\eqref{eq:app-assoc-loss}--\eqref{eq:app-raw-writes}.

Algorithm~\ref{alg:app-fast-weight} summarizes the complete write--read procedure. The superscript $b$ indexes the TTT block; each block owns an independent learned initialization $\boldsymbol{\Theta}^{0,b}$. The block output becomes the token stream processed by the next block, whereas its adapted fast weights are local to that block.

\begin{algorithm}[H]
\caption{Source-only fast-weight write and query read}
\label{alg:app-fast-weight}
\small
\setlength{\tabcolsep}{0pt}
\renewcommand{\arraystretch}{1.15}
\begin{tabular}{@{}p{0.14\columnwidth}p{0.82\columnwidth}@{}}
\textbf{Input:} & $\mathbf{S}$, $\mathbf{R}$, and $\{\boldsymbol{\Theta}^{0,b}\}_{b=1}^{B}$\\
\textbf{Output:} & Pixel-aligned Gaussian set $\mathcal{G}$\\[1mm]
\multicolumn{2}{@{}l}{\textit{Initialize}}\\[-0.5mm]
1: & $\mathbf{X}^{0}\leftarrow[\mathbf{S};\mathbf{R}]$\\[0.5mm]
\multicolumn{2}{@{}l}{\textit{Adapt and read in each TTT block}}\\[-0.5mm]
2: & \textbf{for} $b=1,\ldots,B$ \textbf{do}\\
3: & \quad $(\mathbf{Q}^{b},\mathbf{K}^{b},\mathbf{V}^{b},
      \boldsymbol{\eta}^{b})\leftarrow
      \operatorname{Project}(\mathbf{X}^{b-1})$\\
4: & \quad $(\mathbf{K}^{b}_{S},\mathbf{V}^{b}_{S},
      \boldsymbol{\eta}^{b}_{S})\leftarrow
      (\mathbf{K}^{b},\mathbf{V}^{b},\boldsymbol{\eta}^{b})_{1:L_S}$\\
5: & \quad $\{\mathbf{G}^{b}_{\ell}\}_{\ell=0}^{2}\leftarrow
      \operatorname{AssocWrite}(\mathbf{K}^{b}_{S},
       \mathbf{V}^{b}_{S},\boldsymbol{\eta}^{b}_{S},
       \boldsymbol{\Theta}^{0,b})$\\
6: & \quad \textbf{for} $\ell=0,1,2$ \textbf{do}\\
7: & \qquad $\boldsymbol{\Delta}^{b}_{\ell}\leftarrow
      \operatorname{NS}_{5}(\mathbf{G}^{b}_{\ell})$\\
8: & \qquad $\mathbf{W}^{b}_{\ell}\leftarrow
      \operatorname{ColNorm}_{\mathbf{W}^{0,b}_{\ell}}
      (\mathbf{W}^{0,b}_{\ell}+\boldsymbol{\Delta}^{b}_{\ell})$\\
9: & \quad \textbf{end for}\\
10: & \quad $\mathbf{Y}^{b}\leftarrow
       h(\mathbf{Q}^{b};\boldsymbol{\Theta}^{b})$
       \hfill\textit{\footnotesize (all rows read)}\\
11: & \quad $\mathbf{X}^{b}\leftarrow
       \operatorname{Block}^{b}(\mathbf{X}^{b-1},\mathbf{Y}^{b})$\\
12: & \textbf{end for}\\[0.5mm]
\multicolumn{2}{@{}l}{\textit{Decode apply-only queries}}\\[-0.5mm]
13: & $\mathcal{G}\leftarrow
       \operatorname{Decode}(\operatorname{QueryRows}(\mathbf{X}^{B}))$\\
14: & Attach $(\tau,c,u)$ to each primitive and \textbf{return} $\mathcal{G}$
\end{tabular}

\end{algorithm}

Each source pixel $u$ is represented by the 12-dimensional ray-conditioned feature
\begin{equation}
    \mathbf{f}(u)=\left[\mathbf{o}(u),\mathbf{d}(u),
    \mathbf{o}(u)\times\mathbf{d}(u),\mathbf{I}(u)\right],
\end{equation}
where $\mathbf{o}$ and $\mathbf{d}$ are the world-space ray origin and direction. Gaussian-query rows are apply-only and read the adapted memory without entering the source-only write. After the final TTT block, each query patch is decoded into $p^2$ Gaussian parameter vectors. The decoder preserves the association between each primitive and its corresponding source observation, denoted by $(\tau,c,u)$ for timestamp, camera, and pixel. We use 24 blocks, hidden dimension 768, patch size $p=8$, GLU expansion ratio 4, and five Newton--Schulz steps.

\subsection{Dynamic Gaussian Modeling}\label{app:motion-cues}
The fast-weight readout produces Gaussians that retain their source-pixel and source-time provenance. This correspondence provides the link needed to assign primitives to tracked actors and propagate only the dynamic subset to a requested target time.
For actor $k$ observed at source time $\tau$ and camera $c$, the motion cue follows the specification in the main paper: a persistent track identity, an image-space support $\mathcal{R}_{k,\tau,c}$, and a world-space translational velocity $\mathbf{v}_k$. An actor is dynamic when
\begin{equation}
    d_k=\mathbf{1}\!\left[\lVert\mathbf{v}_k\rVert_2>
    \tau_v\right].
    \label{eq:app-dynamic-rule}
\end{equation}
For GT Cues, $\tau_v=0.5$ m/s. For Estimated Cues, the speed threshold is $0.1$ normalized scene-coordinate units per second.

\paragraph{Object support and primitive assignment.}
A projected or detected box $\mathcal{B}_{k,\tau,c}$ defines the image-space support $\mathcal{R}_{k,\tau,c}$. Our final inference configuration uses this box support directly, without SAM2 refinement. We additionally evaluate SAM2~\cite{ravi2024sam2} as an optional refinement, giving the two support masks
\begin{equation}
    \begin{aligned}
    \mathbf{M}^{\mathrm{box}}_{k,\tau,c}(u)
    &=\mathbf{1}[u\in\mathcal{B}_{k,\tau,c}],\\
    \mathbf{M}^{\mathrm{SAM2}}_{k,\tau,c}
    &=\mathrm{SAM2}(\mathbf{I}_{\tau,c},\mathcal{B}_{k,\tau,c}).
    \end{aligned}
    \label{eq:app-sam-mask}
\end{equation}
Both representations provide binary supports at the reconstruction resolution. Although a box may include nearby background pixels, the comparison below shows that fine segmentation is not essential to the effectiveness of our dynamic modeling.

Because Gaussian $j$ retains its originating pixel $\pi(j)=(\tau_j,c_j,u_j)$, no separate 3D segmentation is needed. The cue-processing stage provides a single persistent actor association $k(j)$ for each supported source pixel. Its instance and dynamic indicators are
\begin{equation}
\begin{aligned}
    z_{j,k}&=\mathbf{1}[k=k(j)],\\
    m_j&=\mathbf{1}\!\left[\sum_k d_kz_{j,k}>0\right].
\end{aligned}
\label{eq:app-pixel-gaussian-assignment}
\end{equation}
The dynamic set for instance $k$ at time $\tau$ is
\begin{equation}
\begin{aligned}
    \mathcal{G}_{\mathrm{dyn}}^{k,\tau}
    &=\{\mathcal{G}_j:z_{j,k}=1,\ d_k=1,\ \tau_j=\tau\},\\
    \mathcal{G}_{\mathrm{sta}}&=\{\mathcal{G}_j:m_j=0\}.
\end{aligned}
\end{equation}
For GT Cues, dataset-provided boxes and instance labels provide spatial support and persistent identities. Annotated velocities are expressed in the coordinate system and scale of the reconstructed scene; the evaluated GT configuration calibrates the velocity scale using annotated object displacements between source observations.

\paragraph{Estimated Cues.}
We compare two ways of constructing object-motion cues from source observations. The first combines YOLO11x detections~\cite{khanam2024yolov11} with BoT-SORT~\cite{aharon2022botsort} to associate objects across frames. The second, adopted in our final configuration, combines YOLO11x detections with bidirectional RAFT correspondences~\cite{teed2020raft}. Optical-flow overlap associates object supports across adjacent source observations within each camera stream, and forward--backward consistency filters unreliable correspondences. Both alternatives instantiate the same cue interface for the trained reconstruction model and require no dataset-provided object boxes, identities, or velocities at inference.

In the RAFT-based alternative, pixel correspondences, reconstructed 3D points, and calibrated source cameras jointly constrain an instance-level 3D translation through robust symmetric reprojection. Known camera poses account for ego-motion, and dividing the estimated translation by the source-time interval yields the velocity for Gaussian propagation. RAFT therefore supplies image correspondences rather than directly predicting 3D velocity. This fixed numerical estimation stage updates neither the reconstruction weights nor the Gaussian parameters through a rendering loss. Because the estimate is constrained by source-image motion and reconstructed geometry, it can accommodate differences in scene scale across datasets, providing a possible explanation for the strong cross-dataset performance of Estimated Cues.

\paragraph{Cue estimation and support refinement.}
Table~\ref{tab:app-motion-cues} compares the two estimators and the optional SAM2 refinement on 8-second nuScenes sequences with 48 source views. RAFT-based reprojection improves all three full-image metrics and dynamic-region PSNR and SSIM over YOLO + BoT-SORT, with comparable dynamic-region LPIPS, regardless of SAM2 refinement. These results motivate its use for Estimated Cues. SAM2 provides modest gains with GT Cues. For the RAFT-based configuration, full-image quality remains nearly unchanged, while dynamic-region metrics improve slightly with refinement. We therefore use box supports without SAM2 in the final configuration, preserving reconstruction quality while avoiding the additional segmentation cost discussed in Section~\ref{app:efficiency}.

\begin{table*}[t]
\centering
\caption{\textbf{Motion-cue estimation and support refinement on nuScenes at 8s / 48 views.} Results with and without SAM2 refinement. All configurations use the same trained reconstruction model. The final Estimated Cues configuration uses RAFT-based reprojection without SAM2.}
\label{tab:app-motion-cues}
\small
\setlength{\tabcolsep}{0pt}
\renewcommand{\arraystretch}{1.18}
\begin{tabular*}{\textwidth}{@{\extracolsep{\fill}}ll*{3}{c}@{\hspace{14pt}}*{3}{c}@{}}
\toprule
\multirow{2}{*}{\textbf{Motion Cues}} & \multirow{2}{*}{\textbf{SAM2}} & \multicolumn{3}{c}{\textbf{Full Image}} & \multicolumn{3}{c}{\textbf{Dynamic Region}} \\
\cmidrule(lr){3-5} \cmidrule(l){6-8}
& & PSNR $\uparrow$ & SSIM $\uparrow$ & LPIPS $\downarrow$ & PSNR $\uparrow$ & SSIM $\uparrow$ & LPIPS $\downarrow$ \\
\midrule
\multirow{2}{*}{GT boxes / velocities} & On & 25.79 & 0.758 & 0.167 & 21.28 & 0.615 & 0.202 \\
& Off & 25.66 & 0.756 & 0.170 & 21.00 & 0.605 & 0.216 \\
\midrule[0.3pt]
\multirow{2}{*}{YOLO + BoT-SORT} & On & 24.00 & 0.733 & 0.193 & 19.49 & 0.528 & 0.258 \\
& Off & 23.82 & 0.729 & 0.196 & 19.45 & 0.529 & 0.258 \\
\midrule[0.3pt]
\multirow{2}{*}{RAFT reprojection} & On & 25.26 & 0.748 & 0.178 & 20.02 & 0.545 & 0.250 \\
& Off & 25.25 & 0.748 & 0.179 & 19.82 & 0.536 & 0.260 \\
\bottomrule
\end{tabular*}
\end{table*}

\paragraph{Nearest-time retention and propagation.}
Aggregating every observation of a moving actor would place several copies of the same geometry along its trajectory. For a target time $t$, let $\mathcal{T}$ be the source timestamps. For both GT Cues and Estimated Cues, we retain all static Gaussians and dynamic primitives only from the two globally nearest source timestamps,
\begin{equation}
    \mathcal{S}(t)=
    \underset{\substack{\mathcal{A}\subseteq\mathcal{T}\\|\mathcal{A}|=2}}
    {\arg\min}\ \sum_{\tau\in\mathcal{A}}|t-\tau|.
    \label{eq:app-nearest-time}
\end{equation}
The target-time Gaussian set is
\begin{equation}
    \mathcal{G}(t)=\mathcal{G}_{\mathrm{sta}}\cup
    \bigcup_k\bigcup_{\tau\in\mathcal{S}(t)}
    \left\{\mathcal{G}_j(t):
    \mathcal{G}_j\in\mathcal{G}_{\mathrm{dyn}}^{k,\tau}\right\}.
    \label{eq:app-target-gaussian-set}
\end{equation}
For a retained dynamic primitive from source time $\tau$, $\Delta t_j=t-\tau$ and
\begin{equation}
\begin{aligned}
    \boldsymbol{\mu}_j(t)&=\boldsymbol{\mu}_j(\tau)
    +\mathbf{v}_k\Delta t_j,\\
    (\mathbf{s}_j(t),\mathbf{r}_j(t),\alpha_j(t),\mathbf{h}_j(t))
    &=(\mathbf{s}_j,\mathbf{r}_j,\alpha_j,\mathbf{h}_j),
\end{aligned}
\label{eq:app-translation-only}
\end{equation}
where $\boldsymbol{\mu}$, $\mathbf{s}$, $\mathbf{r}$, $\alpha$, and $\mathbf{h}$ denote center, scale, Gaussian orientation, opacity logit, and appearance coefficients. Static centers are unchanged.

The same two-nearest-timestamp rule applies to both cue settings; they differ only in how actor support, identity, and velocity are obtained. The $0.5$ m/s threshold used to define GT dynamic actors is distinct from the threshold for evaluation regions, which is applied only after rendering.

We intentionally estimate translation but not object rotation. The available cue provides instance membership across frames, not a one-to-one correspondence between the same 3D surface points. Such correspondences are required to recover a stable rotation. In driving imagery they are further weakened by self-occlusion, changing viewpoints, reflective surfaces, articulated motion, and nearly symmetric vehicles. A noisy angular estimate would rotate every Gaussian about an uncertain object center, causing a positional error that increases with its distance from that center. In contrast, the nearest-time rule makes $|\Delta t_j|$ small: source views are spaced by 0.5 seconds and supervision or evaluation views lie between them. Over this interval, translation accounts for the dominant image-space displacement, while keeping the locally decoded scale, orientation, and appearance is a more stable approximation.

\subsection{Training Objective Details}\label{app:training-objective}
Target-time propagation determines where a moving actor is rendered, but accurate reconstruction also requires sufficient supervision on its comparatively small image support. We therefore next specify the scene-wide and dynamic-focused terms used during training.
We first state the objective in its unexpanded form:
\begin{equation}
    \mathcal{L}=\mathcal{L}_{\mathrm{scene}}
    +\lambda_{\mathrm{dyn}}\mathcal{L}_{\mathrm{dyn}}
    +\lambda_{\mathrm{warp}}\mathcal{L}_{\mathrm{warp}}
    +\lambda_{\mathrm{floor}}\mathcal{L}_{\mathrm{floor}}.
    \label{eq:app-loss-unexpanded}
\end{equation}
This decomposition separates the scene-wide reconstruction objective from the three terms that specifically protect moving regions. We now define every term.

Let $\hat{\mathbf{I}}_v,\mathbf{I}_v\in[0,1]^{3\times H\times W}$ be the rendered and ground-truth images of training target $v$, and let $\mathbf{M}_v\in\{0,1\}^{H\times W}$ be the dynamic mask formed from the coarse supports of moving actors in that view. We suppress the view subscript below when no ambiguity arises and set
\begin{equation}
    w(u)=1+\beta\mathbf{M}(u),\qquad \beta=5.
    \label{eq:app-pixel-weight}
\end{equation}
Pixels inside the mask receive weight $1+\beta=6$, and all other pixels retain unit weight. The scene objective is
\begin{equation}
\begin{aligned}
    \mathcal{L}_{\mathrm{scene}}
    ={}&\lambda_{\mathrm{rgb}}\mathcal{L}_{\mathrm{rgb}}^{\mathrm{boost}}
    +\lambda_{\mathrm{perc}}\mathcal{L}_{\mathrm{perc}}^{\mathrm{boost}}\\
    &+\lambda_{\mathrm{depth}}\mathcal{L}_{\mathrm{depth}}
    +\lambda_{\mathrm{opa}}\mathcal{L}_{\mathrm{opacity}}.
\end{aligned}
\label{eq:app-scene-loss}
\end{equation}

\paragraph{Appearance terms.}
The weighted photometric loss averages the squared residual over pixels and RGB channels:
\begin{equation}
    \mathcal{L}_{\mathrm{rgb}}^{\mathrm{boost}}
    =\frac{\sum_v\sum_u w_v(u)
    \lVert\hat{\mathbf{I}}_v(u)-\mathbf{I}_v(u)\rVert_2^2}
    {3\sum_v\sum_u w_v(u)}.
    \label{eq:app-rgb-loss}
\end{equation}
Let $\ell_{\mathrm{perc}}$ be the fixed VGG-19 feature distance. We preserve its full-image comparison and add a second comparison in which both images are masked before feature extraction:
\begin{equation}
\begin{aligned}
    \mathcal{L}_{\mathrm{perc}}^{\mathrm{boost}}
    ={}&\ell_{\mathrm{perc}}(\hat{\mathbf{I}},\mathbf{I})\\
    &+\beta\,\ell_{\mathrm{perc}}(
    \mathbf{M}\odot\hat{\mathbf{I}},
    \mathbf{M}\odot\mathbf{I}).
\end{aligned}
\label{eq:app-perceptual-loss}
\end{equation}
The full-image term preserves global appearance, whereas the masked term prevents the much larger background from dominating perceptual supervision.

\paragraph{Relative-depth term.}
A frozen Depth Anything V2 teacher~\cite{yang2024depthanythingv2} with a ViT-S backbone predicts relative disparity $d_s^\star$ for each source image $s$ without gradients. For source pixel $u$, let $\mathbf{x}_s(u)$ be its decoded Gaussian center in normalized scene coordinates and $\bar{\mathbf{x}}_s(u)=[\mathbf{x}_s(u)^\top,1]^\top$ its homogeneous coordinates. The source camera transform gives $z_s(u)=[T_s^{w\to c}\bar{\mathbf{x}}_s(u)]_z$. The predicted inverse depth is $\hat d_s(u)=1/\max(z_s(u),10^{-2})$.

We normalize each map independently within its source view. With $m(d)=\operatorname{median}_{u'} d(u')$, the normalization and residual are
\begin{equation}
    \mathcal{N}(d)(u)=\frac{d(u)-m(d)}
    {\operatorname{mean}_{u'}|d(u')-m(d)|+\varepsilon_d},
    \quad \varepsilon_d=10^{-6}.
    \label{eq:app-disparity-normalization}
\end{equation}
\begin{equation}
    \delta_s(u)=\mathcal{N}(\hat d_s)(u)-\mathcal{N}(d_s^\star)(u).
\end{equation}
Let $\mathcal{S}_{\mathrm{valid}}$ contain the source views with valid camera poses in the local sequence-parallel shard. The source dynamic mask $\mathbf{M}_s^{\mathrm{src}}$ gives the pixel weight $w_s^{\mathrm{src}}(u)=1+5\mathbf{M}_s^{\mathrm{src}}(u)$. The depth loss is
\begin{equation}
    \mathcal{L}_{\mathrm{depth}}=
    \frac{\sum_{s\in\mathcal{S}_{\mathrm{valid}}}\sum_u
    w_s^{\mathrm{src}}(u)\,\mathrm{smoothL1}(\delta_s(u))}
    {\sum_{s\in\mathcal{S}_{\mathrm{valid}}}\sum_u w_s^{\mathrm{src}}(u)}.
    \label{eq:app-depth-loss}
\end{equation}
Here $\mathrm{smoothL1}(x)$ equals $x^2/2$ for $|x|<1$ and $|x|-1/2$ otherwise. The depth loss is zero when $\mathcal{S}_{\mathrm{valid}}$ is empty.

\paragraph{Opacity terms.}
Let $a_j=\mathrm{sigmoid}(\alpha_j)$ be Gaussian opacity and let $m_j$ be the dynamic indicator in Eq.~\eqref{eq:app-pixel-gaussian-assignment}. We assign
\begin{equation}
    \gamma_j=\gamma_{\mathrm{sta}}(1-m_j)+\gamma_{\mathrm{dyn}}m_j,
    \qquad (\gamma_{\mathrm{sta}},\gamma_{\mathrm{dyn}})=(1,0.01),
\end{equation}
and use
\begin{equation}
\begin{aligned}
    \mathcal{L}_{\mathrm{opacity}}
    &=\frac{\sum_j\gamma_j a_j}{\sum_j\gamma_j},\\
    \mathcal{L}_{\mathrm{floor}}
    &=\frac{\sum_jm_j[\tau-a_j]_+}{\sum_jm_j},
    \qquad \tau=0.1.
\end{aligned}
\label{eq:app-opacity-losses}
\end{equation}
The sparsity penalty therefore remains strong for static primitives but is reduced by a factor of 100 for dynamic ones. The hinge-like floor is active only when a dynamic Gaussian falls below opacity $\tau$.

\paragraph{Robust dynamic-region term.}
Define the channel-wise Charbonnier penalty and a normalized masked comparison by
\begin{equation}
\begin{aligned}
    \rho_{\varepsilon_c}(a,b)&=\sqrt{(a-b)^2+\varepsilon_c^2},\\
    e_{\varepsilon_c}(\mathbf{P},\mathbf{T};u)
    &=\sum_{c=1}^{3}\rho_{\varepsilon_c}
    (\mathbf{P}_c(u),\mathbf{T}_c(u)),\\
    \mathcal{C}_{\varepsilon_c}(\mathbf{P},\mathbf{T};\mathbf{A})
    &=\frac{\sum_u\mathbf{A}(u)
    e_{\varepsilon_c}(\mathbf{P},\mathbf{T};u)}
    {3\sum_u\mathbf{A}(u)},\qquad \varepsilon_c=10^{-3}.
\end{aligned}
\label{eq:app-charbonnier}
\end{equation}
The direct dynamic reconstruction term is
\begin{equation}
    \mathcal{L}_{\mathrm{dyn}}=
    \mathcal{C}_{\varepsilon_c}(\hat{\mathbf{I}},\mathbf{I};\mathbf{M}).
    \label{eq:app-dynamic-loss}
\end{equation}

\paragraph{Camera-aware temporal term.}
Let $t_v$ and $c_v$ denote the timestamp and camera identity of target view $v$. After sorting the targets of each camera independently, $\mathcal{P}$ contains every consecutive pair $(a,b)$ from the same stream, so $c_a=c_b$ and $\Delta t_{ab}=t_b-t_a>0$. This restriction prevents a camera change from being interpreted as temporal motion.

Let $\mathbf{q}_a^{xy}(u)\in\mathbb{R}^2$ be the first two components of the motion map at pixel $u$ in view $a$, following the coordinate convention used by the training data. The bounded displacement field and the backward warp are
\begin{equation}
\begin{aligned}
    \mathbf{f}_{ab}(u)
    &=\operatorname{clip}\!\left(
    s_w\Delta t_{ab}\mathbf{q}_a^{xy}(u),-f_{\max},f_{\max}\right),\\
    \mathcal{W}_{ab}(\hat{\mathbf{I}}_a)(u)
    &=\operatorname{Bilinear}\!\left(
    \hat{\mathbf{I}}_a,u+\mathbf{f}_{ab}(u)\right),
\end{aligned}
\label{eq:app-warp-operator}
\end{equation}
where clipping is applied to each displacement component, $s_w=1$, and $f_{\max}=24$ pixels. Define the sampling-validity indicator
$\mathbf{V}_{ab}(u)=\mathbf{1}[u+\mathbf{f}_{ab}(u)\in\Omega]$ for image domain $\Omega$, and the pairwise supervision mask
\begin{equation}
    \mathbf{A}_{ab}(u)=\max\!\left(
    \mathbf{M}_a(u),\mathbf{M}_b(u)\right)\mathbf{V}_{ab}(u).
    \label{eq:app-warp-mask}
\end{equation}
The temporal loss is the normalized Charbonnier residual over all valid same-camera pairs:
\begin{equation}
    \mathcal{L}_{\mathrm{warp}}
    =\frac{\displaystyle
    \sum_{(a,b)\in\mathcal{P}}\sum_u
    \mathbf{A}_{ab}(u)\,
    e_{\varepsilon_c}\!\left(
    \mathcal{W}_{ab}(\hat{\mathbf{I}}_a),\mathbf{I}_b;u\right)}
    {\displaystyle
    3\sum_{(a,b)\in\mathcal{P}}\sum_u\mathbf{A}_{ab}(u)}.
    \label{eq:app-warp-loss}
\end{equation}
As in the other masked terms, $\mathcal{L}_{\mathrm{warp}}$ is defined as zero when $\mathcal{P}$ is empty or the denominator is zero.

Substituting Eq.~\eqref{eq:app-scene-loss} into Eq.~\eqref{eq:app-loss-unexpanded} gives
\begin{equation}
\begin{aligned}
    \mathcal{L}
    =&\lambda_{\mathrm{rgb}}\mathcal{L}_{\mathrm{rgb}}^{\mathrm{boost}}
    +\lambda_{\mathrm{perc}}\mathcal{L}_{\mathrm{perc}}^{\mathrm{boost}}\\
    &+\lambda_{\mathrm{depth}}\mathcal{L}_{\mathrm{depth}}
    +\lambda_{\mathrm{opa}}\mathcal{L}_{\mathrm{opacity}}\\
    &+\lambda_{\mathrm{dyn}}\mathcal{L}_{\mathrm{dyn}}
    +\lambda_{\mathrm{warp}}\mathcal{L}_{\mathrm{warp}}
    +\lambda_{\mathrm{floor}}\mathcal{L}_{\mathrm{floor}}.
\end{aligned}
\label{eq:app-loss-expanded}
\end{equation}
We use $\lambda_{\mathrm{rgb}}=1$, $\lambda_{\mathrm{perc}}=0.5$, $\lambda_{\mathrm{depth}}=\lambda_{\mathrm{opa}}=0.01$, $\lambda_{\mathrm{dyn}}=0.1$, and $\lambda_{\mathrm{warp}}=\lambda_{\mathrm{floor}}=0.05$. A masked loss is defined as zero when its mask is empty; $\mathcal{L}_{\mathrm{warp}}=0$ when no valid same-camera pair exists.

\begin{table}[t]
\centering
\caption{\textbf{Runtime with different motion cues at 8s / 48 views.} Times are averaged per output image and include cue construction where applicable.}
\label{tab:app-cue-efficiency}
\small
\setlength{\tabcolsep}{0pt}
\renewcommand{\arraystretch}{1.18}
\begin{tabular*}{\linewidth}{@{\extracolsep{\fill}}lcc@{}}
\toprule
\textbf{Motion Cues} & \textbf{SAM2 On} & \textbf{SAM2 Off} \\
\midrule
GT boxes / velocities & 39.5~ms & 20.6~ms \\
YOLO + BoT-SORT & 50.8~ms & 31.8~ms \\
RAFT reprojection & 57.2~ms & 37.9~ms \\
\bottomrule
\end{tabular*}
\end{table}

\subsection{Dynamic-Region Metric Computation}\label{app:dynamic-metrics}
At evaluation time, we apply masks derived from dataset annotations after rendering to compute dynamic-region metrics.
Let $\mathbf{M}_v\in\{0,1\}^{H\times W}$ denote the dynamic mask for target view $v$, formed by the union of projected boxes whose annotated speed exceeds $0.5$ m/s. We evaluate only views for which $\sum_u \mathbf{M}_v(u)>0$. Predictions and targets are first clamped to $[0,1]$. Importantly, we neither crop individual boxes nor zero out the background before computing the metrics; instead, the mask is applied when aggregating the corresponding error or quality map.

For dynamic PSNR, we compute the mean squared error over the masked RGB values,
\begin{equation}
    \begin{aligned}
        \mathrm{MSE}_{\mathrm{dyn}}^{(v)}
        &=
        \frac{\sum_u \mathbf{M}_v(u)\lVert \hat{\mathbf{I}}_v(u)-\mathbf{I}_v(u)\rVert_2^2}
        {3\sum_u \mathbf{M}_v(u)},\\
        \mathrm{PSNR}_{\mathrm{dyn}}^{(v)}
        &=-10\log_{10}\mathrm{MSE}_{\mathrm{dyn}}^{(v)}.
    \end{aligned}
\end{equation}
For dynamic SSIM, we first compute the standard dense SSIM map $\mathbf{S}_v(u)$ on the full image, average it across color channels, and then retain only dynamic pixels:
\begin{equation}
    \mathrm{SSIM}_{\mathrm{dyn}}^{(v)}
    =
    \frac{\sum_u \mathbf{M}_v(u)\mathbf{S}_v(u)}{\sum_u \mathbf{M}_v(u)}.
\end{equation}
For dynamic LPIPS, we use the spatial output of the AlexNet-based LPIPS model. Let $\mathbf{L}_v(q)$ be its distance map and let $\mathcal{A}$ denote area resampling from image resolution to the resolution of $\mathbf{L}_v$. The feature-space mask is
\begin{equation}
    \begin{aligned}
        \widetilde{\mathbf{M}}_v(q)
        &=\mathbf{1}\!\left[\mathcal{A}(\mathbf{M}_v)(q)>0\right],\\
        \mathrm{LPIPS}_{\mathrm{dyn}}^{(v)}
        &=
        \frac{\sum_q \widetilde{\mathbf{M}}_v(q)\mathbf{L}_v(q)}
        {\sum_q \widetilde{\mathbf{M}}_v(q)}.
    \end{aligned}
\end{equation}
Thus, an LPIPS location is included whenever its corresponding resampling cell has nonzero dynamic-mask coverage. The reported dataset-level dynamic metrics are arithmetic means of the per-view values over valid target views.

\subsection{Computational Efficiency}
\label{app:efficiency}
Table~\ref{tab:app-cue-efficiency} extends the 8-second, 48-view evaluation in Figure~6 of the main paper, GT Cues require 20.6~ms per output image. Including cue construction, our final RAFT-based Estimated Cues require 37.9~ms, compared with DGGT's 120.7~ms per output image, yielding a $3.2\times$ speedup. The GT-cue configuration achieves a $5.9\times$ speedup over the same baseline. Omitting SAM2 reduces the RAFT-based runtime by 33.7\% (from 57.2 to 37.9~ms) while preserving full-image quality and most of the dynamic-region performance. Notably, DGGT's reported runtime excludes sky-mask preprocessing~\cite{chen2025dggt}. Its official nuScenes pipeline generates sky masks offline using SegFormer, and its inference code loads these masks before timing begins. Our method remains faster even without accounting for this additional preprocessing cost.

\section{Long-Horizon Streaming Demonstration}\label{app:long-horizon-demo}
\paragraph{Motivation and scope.}
The official releases of nuScenes, Waymo, and Argoverse 2 organize driving sequences into short segments of at most 20 seconds. Standard evaluation is therefore naturally restricted to clips contained within these segment boundaries; accordingly, the main-paper nuScenes duration sweep evaluates intervals of up to 16 seconds. We additionally seek to understand whether \method can maintain a coherent scene representation over substantially longer continuous streams. Because this analysis exceeds the scope of the benchmark, it is included \textbf{only} in the \emph{Long-Horizon Reconstruction} portion of the video demonstration. The stream construction and soft-reset procedure described below are \textbf{not used} for any result reported in a table, any qualitative image in the submission, or any other portion of the video demonstration.

\paragraph{Constructing continuous streams.}
Although nuScenes distributes its recordings as separate 20-second segments, the original timestamps reveal that some nominally separate segments are consecutive parts of the same recording. For this demonstration, we concatenate only adjacent segments whose timestamp gap is less than one second, while preserving their original chronological order, camera observations, poses, and calibration. We therefore recover recorded temporal continuity across an artificial dataset boundary rather than compose unrelated scenes. The recovered stream is divided into non-overlapping chunks of 160 raw 10 Hz timestamps. Within each chunk, source timestamps are $\{0,5,\ldots,155\}$, giving 32 source timestamps and $32\times3=96$ input views from the three front cameras. We render all 160 timestamps and all three cameras, or 480 views per chunk, to form the long-horizon video.

\paragraph{Memory drift beyond the training horizon.}
Although the recovered streams remain physically continuous, their duration is far beyond the training distribution. Carrying the TTT state across chunks causes the fast-weight memory to accumulate observations over hundreds of frames. Small approximation errors in successive writes can then compound, gradually moving the adapted weights away from a stable scene representation and degrading reconstruction quality. The resulting drift is thus caused by the out-of-distribution sequence length, rather than by a discontinuity introduced during stream construction.

\paragraph{Soft reset.}
To stabilize memory in this long-horizon demonstration, we apply a lightweight soft reset at each valid chunk boundary. Let $\mathbf{W}^{0,b}_{\ell}$ be a checkpoint fast-weight matrix and $\mathbf{W}^{c-1,b}_{\ell}$ its adapted value after chunk $c-1$. We retain a clipped and attenuated portion of the previous deviation from the checkpoint:
\begin{equation}
\begin{aligned}
    \boldsymbol{\Delta}^{c-1,b}_{\ell}
    &=\mathbf{W}^{c-1,b}_{\ell}-\mathbf{W}^{0,b}_{\ell},\\
    \overline{\boldsymbol{\Delta}}^{c-1,b}_{\ell}
    &=\boldsymbol{\Delta}^{c-1,b}_{\ell}
    \min\!\left(1,
    \frac{\gamma}{\lVert\boldsymbol{\Delta}^{c-1,b}_{\ell}\rVert_F+\varepsilon}
    \right),\\
    \mathbf{W}^{c,b}_{\ell,\mathrm{in}}
    &=\mathbf{W}^{0,b}_{\ell}
    +\beta\overline{\boldsymbol{\Delta}}^{c-1,b}_{\ell},
    \qquad \beta=0.25,\quad\gamma=0.5.
\end{aligned}
\label{eq:app-soft-reset}
\end{equation}
Only the last six of the 24 TTT blocks, i.e., blocks 18--23 under zero-based indexing, carry this deviation. The resulting $\mathbf{W}^{c,b}_{\ell,\mathrm{in}}$ initializes the standard source-only write--read operator for chunk $c$; all earlier blocks use their checkpoint weights. State is carried only when chunk $c$ immediately follows chunk $c-1$ in the same recovered stream and a valid previous TTT state exists. This selective carry preserves useful recent adaptation while clipping, attenuation, and the checkpoint anchor prevent uncontrolled drift.

\begin{figure}[t]
    \centering
    \includegraphics[width=\columnwidth]{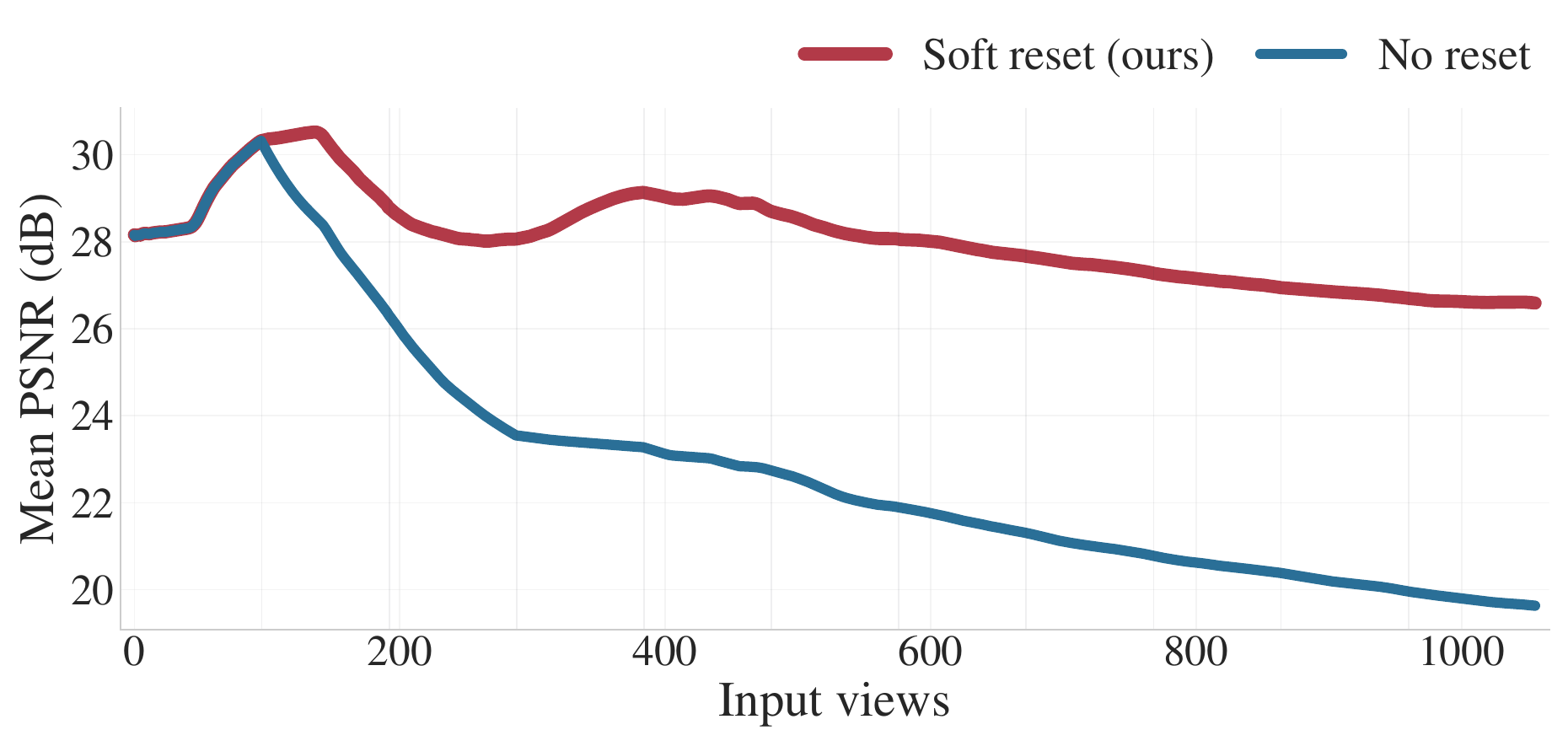}
    \caption{\textbf{Effect of soft reset in the long-horizon video demonstration.} Cumulative mean PSNR on the continuous stream recovered solely for the \emph{Long-Horizon Reconstruction} portion of the video. Soft reset carries a clipped and attenuated deviation in the last six TTT blocks, whereas unrestricted carry transfers all adapted fast weights unchanged. This analysis is not part of the standard quantitative or qualitative evaluation.}
    \label{fig:softreset_compare}
\end{figure}

Figure~\ref{fig:softreset_compare} isolates the effect of this demo-specific stabilization. The two strategies behave similarly in the first chunk, where no previous state is available, but diverge as the stream grows. Soft reset maintains stable reconstruction quality over more than one thousand input views and raises the final cumulative mean PSNR from 19.63 to 26.59 dB relative to unrestricted state carry. This result supports the use of soft reset for the long-horizon demonstration: it preserves useful cross-chunk memory while preventing the progressive deterioration observed when adaptation is accumulated without control.

\section{Future Work}\label{app:future-work}
Our motion-aware modeling alleviates temporal inconsistency when a reliable object mask and correspondence are available, but it cannot fully recover spatial detail that is absent from the input observations. A promising direction is therefore to introduce scale-aware feature extraction and object-centric temporal association, so that small actors retain dedicated high-resolution representations across frames. Combining these components with uncertainty-aware motion estimation or adaptive Gaussian allocation may further improve the reconstruction of small moving objects without compromising the efficiency and stability of the current framework.

\end{document}